\documentclass[10pt,twocolumn,letterpaper]{article}

\usepackage[pagenumbers]{cvpr}%

\usepackage{algorithm}
\usepackage[noend]{algpseudocode}
\usepackage{xcolor}
\usepackage{colortbl}

\newcommand{\ours}{Imprint Learning\xspace}
\newcommand{\sg}{\operatorname{sg}}
\newcommand{\E}{\mathbb{E}}
\newcommand{\menu}{\mathcal{S}}
\usepackage{xurl}

\definecolor{cvprblue}{rgb}{0.21,0.49,0.74}
\usepackage[pagebackref,breaklinks,colorlinks,allcolors=cvprblue]{hyperref}

\title{Imprint Learning for Few-Step Generative Modeling}

\author{Ray Zhang \qquad Weirui Ye\\[4pt]
MIT CSAIL}

\newcommand{\MainTab}{Tab.~\ref{tab:main}}
\newcommand{\MainSecPick}{Sec.~\ref{sec:pick}}
\newcommand{\MainSecCost}{Sec.~\ref{sec:exp_signal}}
\newcommand{\MainFigInherit}{Fig.~\ref{fig:inherit}}
\newcommand{\MainFigPlug}{Fig.~\ref{fig:signal}}
\newcommand{\MainTabGeneral}{Tab.~\ref{tab:general}}
\newcommand{\MainSecInherit}{Sec.~\ref{sec:inherit}}
\newcommand{\MainSecMatch}{Sec.~\ref{sec:drift}}
\newcommand{\MainSecSetup}{Sec.~\ref{sec:exp_setup}}
\newcommand{\MainSecPrelim}{Sec.~\ref{sec:prelim}}
\newcommand{\MainAlg}{Alg.~\ref{alg:imprint}}
\newcommand{\MainEqAttr}{Eq.~\eqref{eq:attr}}
\newcommand{\MainEqField}{Eq.~\eqref{eq:field}}
\newcommand{\MainEqLoss}{Eq.~\eqref{eq:loss}}
\providecolor{muted}{gray}{0.45}

\begin{document}
\twocolumn[{%
\renewcommand\twocolumn[1][]{#1}%
\maketitle
\vspace{-1.6em}
\begin{center}
  \includegraphics[width=\textwidth]{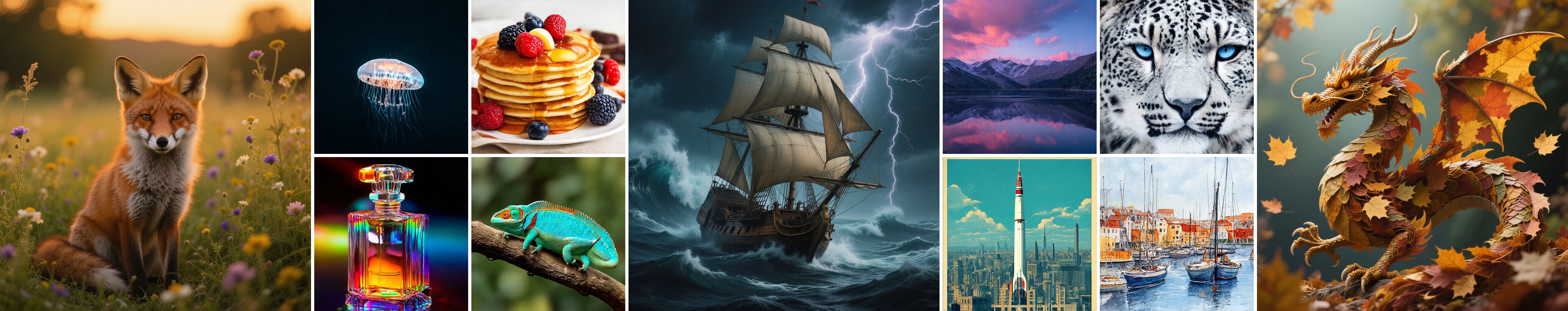}
  \captionof{figure}{\textbf{Samples from students (4 NFE) post-trained with Imprint Learning.} Large tiles are Qwen-Image at \mbox{$1024\times1024$} resolution, and small tiles are SD3.5-Medium at \mbox{$512\times512$}.}
  \label{fig:teaser}
\end{center}%
\vspace{0.6em}
}]
\begin{abstract}
Interactive image creation demands fast generative models that produce diverse images faithful to user prompts.
Compressing a multi-step teacher generator into a few-step student accelerates sampling, but often sacrifices output diversity or realism.
We show that a student's diversity and compositional accuracy track those of its teacher-generated targets, enabling effective per-prompt target selection, which unlocks much larger gains when the matching loss preserves those targets.
We therefore introduce \ours, a post-training framework that pairs target selection with an attraction field designed to preserve the selected targets’ properties when matching completed student samples in the teacher’s feature space.
This method separates layout learning from refinement of the student's own generations, requiring no reference images or external rewards.
At \mbox{$512\times512$} resolution, our 4-step SD3.5-Medium student achieves the lowest FID and highest diversity among the evaluated few-step baselines, including those trained with real images or rewards.
\ours matches or exceeds its teacher targets in FID, diversity, and GenEval at 5.2$\times$ lower inference latency.
Our method provides a scalable objective for training fast generators of diverse, high-quality images.
Code is available at \href{https://rayryz.github.io/imprint-learning/}{this website}.

\end{abstract}

\section{Introduction}
\label{sec:intro}

\begin{figure*}[t]
  \centering
  \includegraphics[width=0.96\textwidth]{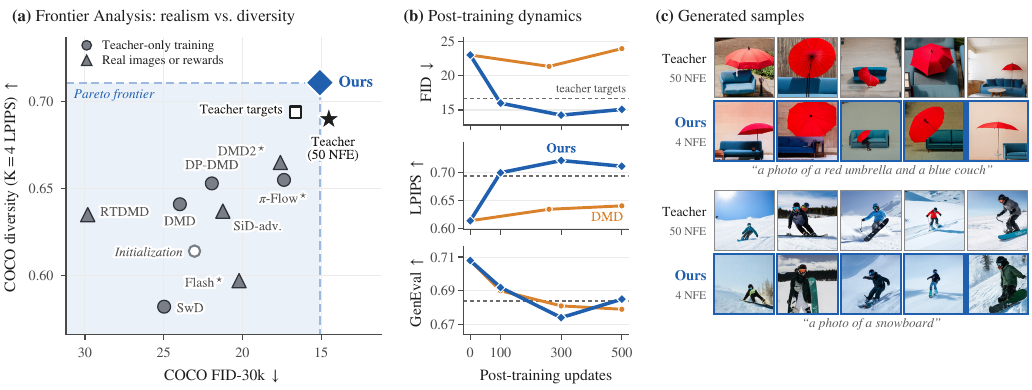}
  \caption{\textbf{Overview of \ours} (\mbox{$512\times512$} SD3.5-Medium). (a)~COCO realism versus diversity for the students of \cref{tab:main}; ours alone forms the students' Pareto frontier (dashed). (b)~From one DMD initialization, 500 updates of ours versus continued DMD; dashed: routed teacher targets. (c)~Five samples per prompt from the 50-NFE teacher and our 4-step student.}
  \label{fig:frontier}
\end{figure*}

Diffusion and flow models synthesize realistic images and videos from text, but samples require many sequential evaluations of a large network, which limits their use in interactive applications~\cite{esser2024sd3,selfforcing2025}.
On-demand generation calls for faster sampling that preserves realism, variation across samples, and adherence to user prompts.

Few-step distillation compresses sampling into one to four network evaluations.
The dominant approach matches the student's output distribution to the teacher's through a critic trained alongside the student~\cite{yin2024dmd,yin2024dmd2,zhou2024sid}, while trajectory-based methods regress the teacher's noise-to-image mapping~\cite{song2023consistency,luo2023lcm}.
Recent systems recover quality with adversarial losses on real image datasets or with external reward models~\cite{yin2024dmd2,dmdr2025}.

However, a persistent difficulty with these methods is \emph{concentration}: few-step objectives, most directly mode-seeking divergences~\cite{xu2025fdistill,xie2024emd}, pull the student toward the teacher's high-density outputs and reduce diversity~\cite{dpdmd2026,onexdistill2026}.
In our evaluation, most baselines are less diverse than the teacher, while most exceed its compositional accuracy.
Critic-based objectives consult the teacher mainly through its score, while trajectory objectives match its outputs pair by pair. Both leave open the complementary question of which teacher outputs the student should learn to preserve.

Teacher-generated targets shape the student's composition vs.\ diversity trade-off.
With initialization and objective fixed, student composition closely tracks target composition within categories, while diversity transfers partially.
The benefit of target design depends on the matching loss: prompt-dependent selection yields much larger realism gains with our loss than with converged DMD loss runs, alongside higher diversity and comparable composition.

We introduce \ours, a critic-free post-training framework combining target selection with a \emph{coupled attraction field}.
The selector chooses each prompt's teacher sampling configuration from teacher statistics~\cite{ho2022cfg,kynkaanniemi2024interval}. The field then attracts completed student samples to targets, with a same-seed preference, and repels them from independent student samples in the teacher's feature space.
After DMD initialization, training only requires the teacher and prompts, without real images or reward models.

We preserve target properties through layout learning and on-policy refinement.
Extending one-step fields~\cite{drifting2026,tfdrift2026,priming2026}, we measure the field on completed rollouts to supervise the layout-setting prediction.
Later predictions use private teacher completions of their own states, keeping student errors out of the shared target pool.
Our loss improves realism and diversity across fixed targets. Selection improves realism and composition over random assignment at a comparable rate.
With identical routed targets, our loss surpasses Teacher-Feature Drifting and $\pi$-Flow~\cite{tfdrift2026,piflow2025} in realism and diversity at similar GenEval.
The four-step student leads compared students in FID and COCO diversity, including methods using real images or rewards, while matching its targets' GenEval and diversity at 5.2$\times$ lower latency.
Our contributions are threefold:
\begin{enumerate}
  \item \textbf{Target design and inheritance.} We show that student composition closely tracks target composition, with partial transfer of diversity, and that the benefit of target selection depends on the matching objective.
  \item \textbf{\ours.} A critic-free post-training framework combining teacher-driven target selection with a coupled field measured on completed rollouts and private teacher completions for on-policy refinement.
  \item \textbf{Experimental validation.} Controlled comparisons isolate target design and matching. Our method achieves the best FID and COCO diversity among compared students and transfers to ImageNet and Qwen-Image.
\end{enumerate}

\section{Related Work}
\label{sec:related}

\paragraph{Few-Step Distillation.}
Few-step distillation trains students to generate an image in one to four network evaluations. Distribution matching methods such as DMD~\cite{yin2024dmd,yin2024dmd2} minimize a divergence between the student and teacher distributions, estimated by a critic trained on student samples. Trajectory methods such as progressive distillation~\cite{salimans2022progressive} and consistency models~\cite{song2023consistency} regress the teacher's noise-to-image mapping. Adversarial losses~\cite{sauer2023add} and reward models~\cite{dmdr2025,rtdmd2026} raise quality. Most prior methods use the teacher in one configuration, as a score or trajectory oracle or as a source of unpaired samples for a teacher-feature discriminator~\cite{sauer2024ladd}. Imprint Learning instead learns from samples that the teacher draws for the student. After initialization, no critic, real images, or rewards are needed.

\paragraph{On-Policy Post-Training.}
Few-step generators face a mismatch between training inputs and sampling inputs. After the first step, the student denoises re-noised copies of earlier student predictions, which training on noised real or teacher images never provides. On-policy training closes this train-test gap by supervising student-visited states, following DAgger~\cite{ross2011dagger} in imitation learning. $\pi$-Flow regresses the teacher's velocity at student-visited states~\cite{piflow2025}. DP-DMD supervises the first step with target prediction and later steps with DMD~\cite{dpdmd2026}. Imprint Learning reverses this assignment. A field measured on completed rollouts matches the layout-setting first prediction as a set, and later predictions regress private teacher continuations of their own states, so student layouts never become shared targets.

\paragraph{Feature-Space Distribution Matching.}
Feature-space objectives match distributions through sample-to-sample comparisons rather than a learned critic. The common form attracts generated samples toward reference samples and repels generated samples from one another, as in maximum mean discrepancy~\cite{gretton2012mmd}. Drifting Models~\cite{drifting2026} train one-step generators on unpaired data with feature-space attraction--repulsion fields. Teacher-Feature Drifting (TFD)~\cite{tfdrift2026} distills one-step generators with fields on re-noised teacher features and Priming Models~\cite{priming2026} add independent negatives at several noise levels. Imprint Learning adopts training fields and independent negatives, but changes the reference set and the point of measurement. The teacher generates the reference set under a per-prompt configuration, each sample favors the same-seed target, and the field is measured on completed few-step rollouts. TFD addresses neither prompt-dependent targets nor later-step supervision. Drifting and Priming fit unpaired real images and therefore need a costly dataset, cannot use a teacher's noise-to-image mapping, and never evaluate finished few-step samples, whereas Imprint Learning needs only the teacher and prompts.

\paragraph{Target Selection.}
IB-Flow~\cite{ibflow2026} adapts timesteps and guidance during distillation. Imprint Learning instead selects each prompt's teacher configuration during training from teacher statistics alone, so the student needs neither a selector nor guidance at inference.

\section{Method}
\label{sec:method}

\begin{figure*}[t]
\centering
\includegraphics[width=0.91\textwidth]{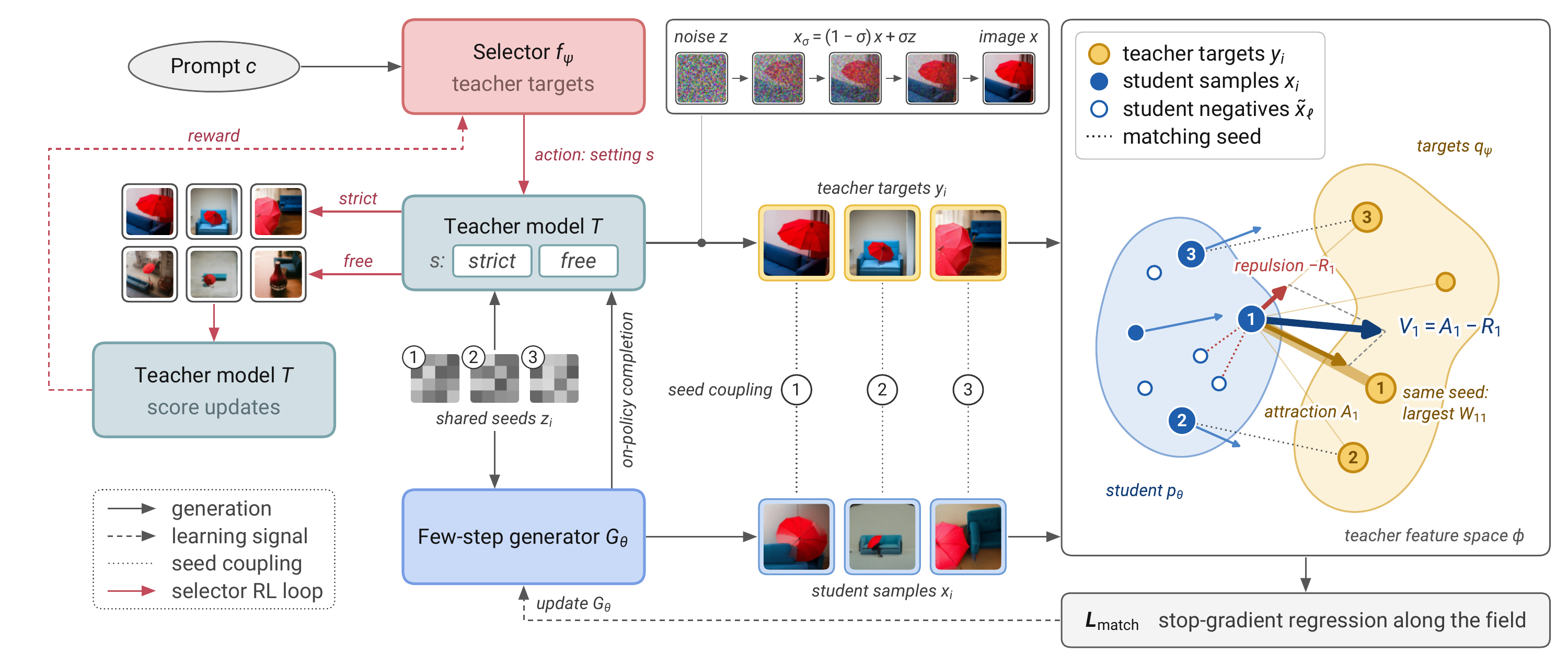}
\caption{\textbf{\ours Methods and Objectives.} A coupled attraction field matches student outputs to teacher targets in frozen teacher features. Private on-policy completions supervise refinement. Teacher-scored exploration trains the target selector (red loop).}
\label{fig:method}
\end{figure*}

\ours treats the target distribution and the matching objective as two complementary design choices.
For each prompt, a lightweight selector chooses which teacher sampling configuration generates the targets (composition vs.\ diversity) and learns from the frozen teacher's sample statistics.
The student matches these targets through a coupled attraction field: starting from the same noise seeds as the teacher, each completed student sample is pulled toward its seed's target and away from independent student samples.
The field supervises the first prediction, while later ones are refined on-policy by the teacher. This requires no critic, real images, or reward models.
\Cref{fig:method} gives an overview, and \cref{alg:imprint} summarizes one update.
We formalize the setting (\cref{sec:prelim}), show that students inherit their targets' composition and diversity (\cref{sec:inherit}), and describe target selection (\cref{sec:pick}), target matching (\cref{sec:drift}), and on-policy refinement (\cref{sec:owned}).

\subsection{Preliminaries and Problem Formulation}
\label{sec:prelim}

\paragraph{Teacher and Target Distributions.}
For prompt $c$ and noise $z,\epsilon\sim\mathcal{N}(0,I)$, the frozen rectified-flow teacher denoises $x_\sigma=(1-\sigma)x_0+\sigma\epsilon$, $\sigma\in[0,1]$.
$T_s(u,\sigma;c)$ integrates the teacher from state $u$ at level $\sigma$ under a sampling configuration $s\in\menu$ that fixes its guidance (\cref{sec:pick}), with $T_s(z;c)=T_s(z,1;c)$.
A selector with parameters $\psi$ chooses $s^\star(c)$, which defines the target distribution
\begin{equation}
  q_\psi(\cdot\mid c)=\operatorname{Law}_{z}\!\left[T_{s^\star(c)}(z;c)\right].
  \label{eq:target_distribution}
\end{equation}

\paragraph{Student and Objective.}
The student $G_\theta$ shares the teacher's architecture and samples in $N{=}4$ steps without guidance by backward simulation~\cite{yin2024dmd2}: from $x^{(0)}=z$, it predicts $\hat x_0^{(k)}=G_\theta(x^{(k)},\sigma_k,c)$ and re-noises $x^{(k+1)}=(1-\sigma_{k+1})\hat x_0^{(k)}+\sigma_{k+1}\epsilon_k$ with fresh $\epsilon_k$.
Its final samples follow $p_\theta(\cdot\mid c)$, which we match to $q_\psi$ in frozen teacher features $\phi$ by
\begin{equation}
  \min_\theta\;\E_{\mathcal B}\big[\mathcal L_{\mathrm{match}}(\theta;\psi,\mathcal B)\big],
  \label{eq:distillation_objective}
\end{equation}
where $\mathcal B$ contains prompts, rollout states, targets, student negatives, and feature noise, and $\mathcal L_{\mathrm{match}}$ is a stop-gradient ($\sg$) field loss (\cref{eq:loss}).

\paragraph{Initialization.}
All studies share a DMD initialization with DMDR's dynamic guidance and renoising~\cite{yin2024dmd2,dmdr2025}.
It uses a fake-score critic but no GAN or reward loss. Nonetheless, the \ours post-training that follows is critic-free.

\subsection{Target Inheritance}
\label{sec:inherit}

\begin{figure}[t]
  \centering
  \includegraphics[width=\linewidth]{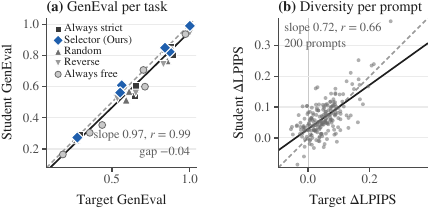}
  \caption{\textbf{Target inheritance} across five strict/free assignments. (a)~Uncentered GenEval by category (dashed: identity); text reports within-category centered statistics. (b)~Teacher/student LPIPS changes from strict to free (K$=$4; 200 COCO captions).}
  \label{fig:inherit}
\end{figure}

\paragraph{Transfer of Composition and Diversity.}
With initialization and objective fixed, the student's composition tracks its targets: across five strict/free assignments, centering each GenEval category gives slope 0.96 and $r{=}0.90$ between target and student accuracy, with a mean student deficit of 0.038 (\cref{fig:inherit}a), and the final routed model ends 0.001 above its targets (\cref{tab:main}).
Diversity transfers as well: on 200 captions, switching from strict to free targets raises teacher and student K$=$4 LPIPS by 0.050 and 0.065, with per-prompt $r{=}0.66$ (\cref{fig:inherit}b).
Since the student inherits what its targets contain, target design controls what it learns, and the matching objective must preserve it.

\subsection{Target Design and Selection}
\label{sec:pick}
\paragraph{Teacher Sampling Configurations.}
$\menu$ holds two configurations that share a guidance scale and condition-degraded negatives~\cite{cdg2026}.
$s_{\mathrm{strict}}$ applies interval guidance~\cite{kynkaanniemi2024interval} over most of the trajectory and amplifies text states at high noise~\cite{textailor2026}, favoring composition. In contrast, $s_{\mathrm{free}}$ starts guidance later, leaving the high-noise steps that set the layout unguided and favoring diversity (\cref{fig:inherit}).

\paragraph{Teacher-Derived Selection Statistics.}
For a subset of training prompts, an exploration set renders every $s\in\menu$ from $K$ shared seeds, $y_i^s=T_s(z_i;c)$, and scores it with the teacher alone.
\emph{Prompt fit} $F$ is the teacher's denoising-loss gap between the empty and the true prompt at intermediate noise levels, with noise shared across configurations. As in diffusion classifiers~\cite{li2023diffclassifier}, it approximates $\log p(y\mid c)-\log p(y)$.
\emph{Realism} $R$ is the negative conditional denoising loss, a likelihood proxy, and \emph{diversity} $D$ is the mean pairwise distance among $\{\phi(y_i^s)\}_i$.
Each statistic $M\in\{R,F,D\}$ is centered over configurations and divided by a running scale, giving comparable relative gains $z_M(s,c)$.

\paragraph{Selector Training and Configuration Selection.}
Because each exploration prompt renders every configuration, selection is a contextual bandit with full-information feedback: prompts are contexts, configurations are actions, and teacher statistics are rewards.
A small MLP $f_\psi$ on pooled prompt embeddings regresses $z_M(s,c)$ from a replay buffer, and every training prompt uses $s^\star(c)=\arg\max_{s\in\menu}\sum_{M}\hat z_M(s,c)$, weighting realism, prompt fit, and diversity equally with no allocation quota (results in \cref{sec:exp_selection}).
The selector never sees student samples, real images, external rewards, or matching-loss gradients.

\subsection{Target Matching}
\label{sec:drift}
A few-step student fixes the layout in its first prediction and then refines states it generated itself, a division of roles also used by DP-DMD~\cite{dpdmd2026}, but its samples are finished only after the last step.
Our \emph{coupled attraction field} is therefore measured on completed rollouts and applied to the initial prediction (\cref{eq:loss}), pairing each sample with its own seed's target and correcting for finite samples (\cref{eq:attr,eq:field}).
It builds on stop-gradient regression with drifting fields~\cite{drifting2026}, re-noised teacher features~\cite{tfdrift2026}, independent negatives~\cite{priming2026}, and Sinkhorn normalization~\cite{sinkhorndrift2026}.

For each prompt, the student completes $K$ rollouts $x_i$ from seeds $z_i$, and the teacher renders same-seed targets $y_j=T_{s^\star(c)}(z_j;c)$.
Each sample draws $k_i\sim\operatorname{Uniform}\{0,1,2\}$ and predicts $\hat x_{0,i}=G_\theta(x_i^{(k_i)},\sigma_{k_i},c)$ from its stored state.
Features $\phi$ are pooled from a middle teacher block applied to inputs re-noised at two levels $\sigma_\phi$. We write $f_i=\phi(x_i)$, $h_i=\phi(\hat x_{0,i})$, and $p_j=\phi(y_j)$. Attraction and repulsion supervise initial predictions ($k_i{=}0$).

\paragraph{Seed-Coupled Attraction.}
For $d_{ij}=\|f_i-p_j\|$, temperature $\tau>0$, and same-seed bonus $b$, define
\begin{equation}
  \bar W_{i\cdot}=\operatorname{softmax}_j\!\big(-d_{ij}/\tau+b\,\mathbf{1}[i{=}j]\big).
  \label{eq:attr}
\end{equation}
One Sinkhorn sweep~\cite{cuturi2013sinkhorn} and row normalization give $\sum_jW_{ij}=1$ and approximately balanced columns, so every target receives a comparable share of attraction, and $A_i=\sum_jW_{ij}p_j-f_i$.
The bonus interpolates between two objectives: $b\to\infty$ recovers same-seed regression, $A_i=p_i-f_i$, the pairing on which DMD's regression loss relied~\cite{yin2024dmd}, while $b{=}0$ gives an unpaired, drifting-style attraction (\cref{sec:exp_ablation}).
A moderate $b$ lets a sample follow its own seed's target unless another is much closer.

\paragraph{Repulsive Transport and Conditional Guidance.}
As negatives, we draw $K'$ independent student samples $\tilde x_\ell$ of the same prompt from fresh seeds without gradients. Log-domain Sinkhorn iterations on $\exp(-\|f_i-\phi(\tilde x_\ell)\|/\tau)$ then give a plan $P$ with unit rows and equal reference mass, and $R_i=\sum_{\ell}P_{i\ell}\phi(\tilde x_\ell)-f_i$.
Because the negatives are independent of the updated samples, no sample is repelled by itself.
Final-sample features $f^\times_\ell$ of the other prompts in the micro-batch give $R_i^\times=\sum_\ell S_{i\ell}f^\times_\ell-f_i$ with $S_{i\cdot}=\operatorname{softmax}_\ell(-\|f_i-f^\times_\ell\|/\tau)$. Weighted by $\beta$, they provide conditional guidance~\cite{drifting2026} (\cref{eq:field}).

\subsection{On-Policy Refinement}
\label{sec:owned}
\paragraph{On-Policy Completion Supervision.}
Later predictions ($k_i{\ge}1$) are supervised by the teacher's continuation of the student's own state, $y'_i=T_{s^\star(c)}(x_i^{(k_i)},\sigma_{k_i};c)$.
Each completion is private to its originating sample and never enters the shared target pool, so intermediate student layouts cannot become targets for other samples.

\paragraph{Finite-Sample Correction and Update Field.}
As $f_i$ reaches its paired target, only mass $1-W_{ii}$ of attraction remains, while same-prompt repulsion keeps full mass.
Scaling repulsion by $1-\beta-W_{ii}$ removes this diagonal mismatch, a leave-one-out correction, and keeps $\beta$ for cross-prompt guidance:
\begin{equation}
  V_i=
  \begin{cases}
    A_i-(1-\beta-W_{ii})R_i-\beta R_i^\times,&k_i=0,\\
    \phi(y'_i)-f_i,&k_i\geq1.
  \end{cases}
  \label{eq:field}
\end{equation}
The correction is approximate, as the two plans differ.

\paragraph{Stop-Gradient Matching Objective.}
The loss is
\begin{equation}
  \mathcal L_{\mathrm{match}}
    =\sum_{\sigma_\phi,\tau}\sum_i
      \big\|h_i-\sg(h_i+V_i)\big\|^2,
  \label{eq:loss}
\end{equation}
summed over the feature noise levels and several temperatures $\tau$.
Its gradient with respect to $h_i$ is $-2V_i$: the field, measured where the student's samples actually end, is applied to the prediction that shaped them.
This is a local surrogate rather than the full rollout gradient, but it needs no backpropagation through the remaining steps and no critic.
The denoising schedule and all hyperparameter values are given in the supplement.\label{sec:schedule}

\begin{algorithm}[t]
\caption{\ours post-training update}
\label{alg:imprint}
\footnotesize
\begin{algorithmic}[1]
\Require teacher $T$, DMD-initialized student $G_\theta$, selector $f_\psi$, prompts $\mathcal C$
\State Render exploration sets; update $f_\psi$ from teacher statistics (\cref{sec:pick})
\ForAll{$c\in\mathcal C$}
  \State Choose $s^\star(c)$; render targets $y_i$ and rollouts $x_i$ from seeds $z_{1:K}$
  \State Draw $k_i\in\{0,1,2\}$; predict $\hat x_{0,i}$; if $k_i{\ge}1$, render private $y'_i$
  \State Draw $K'$ independent student negatives without gradients
\EndFor
\State Form $V_i$ (\cref{eq:field}); update $\theta$ on $\mathcal L_{\mathrm{match}}$ (\cref{eq:loss})
\end{algorithmic}
\end{algorithm}

\providecolor{oursbg}{HTML}{EAF1FA}
\providecolor{muted}{gray}{0.45}
\providecolor{grouptext}{gray}{0.25}
\providecommand{\cmark}{Y}%
\providecommand{\xmark}{\textcolor{muted}{N}}%
\providecommand{\grouprow}[2]{\multicolumn{#1}{l}{\textit{\textcolor{grouptext}{#2}}}\\[1pt]}

\section{Experiments}
\label{sec:exp}

 We test whether the student preserves teacher quality at lower cost (\cref{sec:exp_main,sec:exp_general}), whether target design helps and depends on the matching objective (\cref{sec:exp_signal,sec:exp_selection}), and which components matter (\cref{sec:exp_ablation}).

\subsection{Experimental Setup}
\label{sec:exp_setup}

\begin{table*}[t]
\caption{\textbf{Comparison with few-step SD3.5-Medium students.}
Students use four unguided steps; plain-CFG teachers use 50 NFE.
Critic: fake-score network or discriminator. Diversity on GenEval prompts (four seeds): LPIPS, DreamSim~\cite{fu2023dreamsim}, and DINOv2~\cite{oquab2024dinov2} Vendi score~\cite{friedman2023vendi}. Group bests are \textbf{bold}; Ours is the mean of three training runs.
$^\star$Official recipe rerun. $^\ddagger$Critic used only for DMD initialization.
$^\S$Quality images generated at \mbox{$1024\times1024$} and downsampled to \mbox{$512\times512$}; latency measured directly at \mbox{$512\times512$}.
$^\dagger$500-update continuation of our initialization (update-matched, not converged). DMD2$^\star$ uses the full 20k-iteration recipe.}
\label{tab:main}
\centering\footnotesize
\setlength{\tabcolsep}{3.2pt}
\renewcommand{\arraystretch}{1.0}
\scalebox{0.96}{\begin{tabular}{l ccc c cccc ccc}
\toprule
 & \multicolumn{3}{c}{Training uses} & Latency & \multicolumn{4}{c}{Quality (COCO; GenEval)} & \multicolumn{3}{c}{Diversity (GenEval prompts)} \\
\cmidrule(lr){2-4}\cmidrule(lr){6-9}\cmidrule(l){10-12}
Method & Real img. & Reward & Critic & (ms)$\downarrow$ & FID-30k$\downarrow$ & CLIP$\uparrow$ & LPIPS$\uparrow$ & GenEval$\uparrow$ & LPIPS$\uparrow$ & DreamSim$\uparrow$ & Vendi$\uparrow$ \\
\midrule
Teacher (SD3.5M; CFG 3.5) & & & & 788 & 14.51 & 26.55 & 0.690 & 0.652 & 0.675 & 0.405 & 2.35 \\
Teacher (SD3.5M; CFG 4.5, default setting) & & & & 788 & 16.41 & 26.65 & 0.678 & 0.671 & 0.662 & 0.379 & 2.29 \\
Teacher, our targets (routed) & & & & 716 & 16.64 & 27.01 & 0.694 & 0.684 & 0.665 & 0.381 & 2.32 \\
\midrule
\grouprow{12}{Teacher only}
DMD$^\dagger$~\cite{yin2024dmd,yin2024dmd2} & \xmark & \xmark & \cmark & 138 & 23.97 & 26.45 & 0.641 & 0.679 & 0.578 & 0.254 & 1.87 \\
SwD$^\S$~\cite{swd2025}                     & \xmark & \xmark & \cmark & 222 & 24.97 & 26.15 & 0.582 & \textbf{0.715} & 0.473 & 0.196 & 1.75 \\
DP-DMD$^\S$~\cite{dpdmd2026}                & \xmark & \xmark & \cmark & 138 & 21.94 & 26.59 & 0.653 & 0.664 & 0.632 & 0.316 & 2.12 \\
$\pi$-Flow$^\star$~\cite{piflow2025}         & \xmark & \xmark & \xmark & 217 & 17.36 & 26.36 & 0.655 & 0.701 & 0.608 & 0.315 & 2.14 \\
\rowcolor{oursbg}
\textbf{\ours{} (Ours)}                      & \xmark & \xmark & \xmark$^\ddagger$ & 138 & \textbf{15.08} & \textbf{27.13} & \textbf{0.711} & 0.685 & \textbf{0.665} & \textbf{0.376} & \textbf{2.34} \\
\midrule
\grouprow{12}{Real images or rewards}
DMD2$^\star$~\cite{yin2024dmd2}              & \cmark & \xmark & \cmark & 138 & 17.59 & 26.08 & 0.665 & \textbf{0.693} & 0.616 & 0.301 & 2.01 \\
RTDMD~\cite{rtdmd2026}                       & \xmark & \cmark & \cmark & 138 & 29.82 & 26.97 & 0.635 & 0.678 & 0.487 & 0.178 & 1.80 \\
SiD-adv.$^\S$~\cite{sidadv2025}             & \cmark & \xmark & \cmark & 138 & 21.24 & 25.88 & 0.637 & 0.633 & 0.604 & 0.311 & 2.05 \\
Flash Diffusion$^{\star,\S}$~\cite{chadebec2025flash} & \cmark & \xmark & \cmark & 138 & 20.21 & 26.41 & 0.597 & 0.590 & 0.571 & 0.338 & \textbf{2.35} \\
\rowcolor{oursbg}
\textbf{\ours{} (Ours)}                      & \xmark & \xmark & \xmark$^\ddagger$ & 138 & \textbf{15.08} & \textbf{27.13} & \textbf{0.711} & 0.685 & \textbf{0.665} & \textbf{0.376} & 2.34 \\
\bottomrule
\end{tabular}}
\end{table*}

\begin{figure*}[t]
\centering
\includegraphics[width=\linewidth]{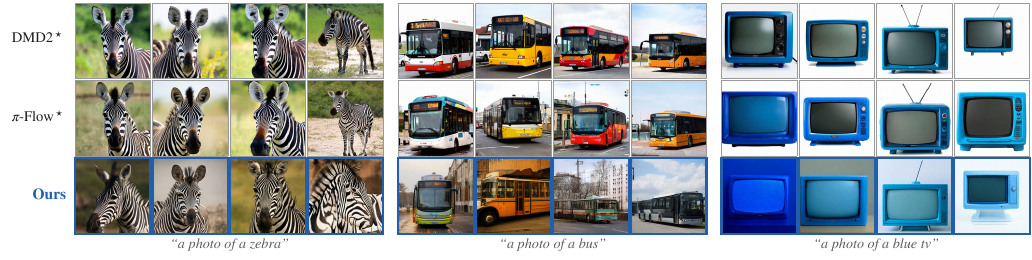}
\caption{\textbf{Qualitative comparison.}
DMD2, $\pi$-Flow, and \ours on three GenEval prompts; each column shares a seed across methods (prompts and seeds selected for display). The baselines repeat one framing and background; \ours varies both.}
\label{fig:qual}
\end{figure*}

\paragraph{Training.}
SD3.5-Medium~\cite{esser2024sd3} uses 25 guided Euler steps~\cite{ho2022cfg} (50 NFE under full guidance). The student's 500-update DMD initialization (\cref{sec:prelim}) reaches FID-30k 23.04 and GenEval 0.708.
We fix 500 post-training updates in advance to match initialization length, following DMDR's equal-length stages~\cite{dmdr2025}.
Each uses 16 prompts from 197k text-to-image-2M captions~\cite{t2i2m} and 16 samples per prompt, without images or reward models.
Main SD3.5 results average three training runs; each ablation averages three independent repetitions.
Across the three runs, the observed ranges are 0.16 FID, 0.02 CLIP, 0.003 LPIPS, and 0.016 GenEval, indicating low run-to-run variability.

\paragraph{Evaluation.}
All SD3.5-Medium metrics use \mbox{$512\times512$} images.
We measure COCO-2014 validation~\cite{lin2014coco} FID-30k~\cite{heusel2017fid,parmar2022cleanfid}, CLIP~\cite{hessel2021clipscore}, and mean pairwise LPIPS~\cite{zhang2018lpips} across four samples per caption (1,000 captions, K$=$4), plus GenEval~\cite{ghosh2023geneval} over three sampling seeds.
Latency is the median at batch size 1 on one H100, generating directly at \mbox{$512\times512$} without downsampling.

\paragraph{Configuration Selection.}
Teacher sweeps and student comparisons used COCO and GenEval prompts disjoint from final evaluation to develop the menu and recipe.
Further held-out evaluations on fresh COCO captions and DPG-Bench~\cite{hu2024ella}, plus HPSv2~\cite{wu2023hpsv2} and PickScore~\cite{kirstain2023pickapic}, appear in the supplement.
The selector uses teacher-derived rewards on training captions; neither the GenEval detector nor evaluation scores enter post-training.

\paragraph{Baselines.}
DMD in \cref{tab:main} continues our initialization for 500 updates with DMD2's loss, without GAN~\cite{yin2024dmd,yin2024dmd2}; \cref{tab:objective} instead reports separate DMD-loss runs trained to convergence.
The \cref{tab:main} continuation matches updates, not GPU time: \ours adds targets, features, student negatives, and exploration.
Full-pipeline comparisons use official baseline schedules and our schedule from \cref{sec:schedule}.

\begin{figure*}[t]
\centering
\includegraphics[width=0.96\linewidth]{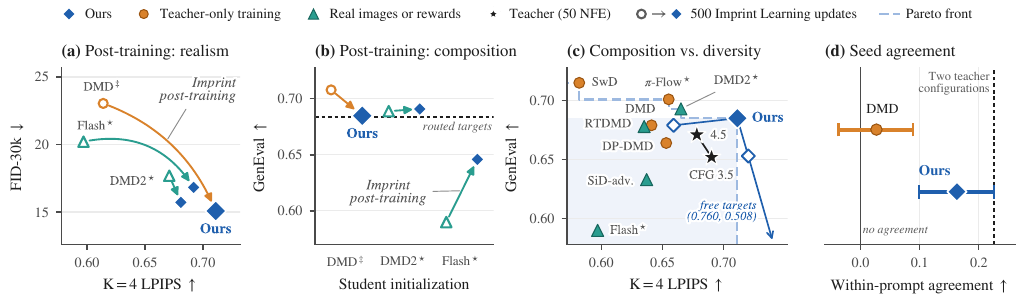}
\caption{\textbf{Post-training other students and seed-level agreement.}
(a, b)~500 \ours updates on three four-step students (hollow: start; diamond: result): (a)~COCO FID vs.\ diversity; (b)~GenEval (dashed: routed targets).
(c)~GenEval vs.\ COCO diversity; teachers use CFG 3.5/4.5; hollow diamonds: our loss with strict (left) and random-20\% (right) targets; arrow: free targets, off-axis (\cref{tab:objective}).
(d)~Within-prompt student--target GenEval agreement (95\% bootstrap intervals); dashed: between teacher configurations; DMD is update-matched from the same initialization.
$^\ddagger$Our shared DMD initialization (\cref{sec:prelim}); DMD2$^\star$ is sampled with our schedule.}
\label{fig:signal}
\end{figure*}

\subsection{Main Results}
\label{sec:exp_main}

Our four-step student attains the best FID, CLIP, and COCO diversity (LPIPS) among all compared students, including those trained with the addition of real image references or rewards (\cref{tab:main}, with samples in \cref{fig:qual}).
It also surpasses the teacher targets it was trained on in FID (15.08 vs.\ 16.64) and diversity (0.711 vs.\ 0.694) while matching their GenEval within 0.001, at 5.2$\times$ lower latency (\cref{fig:frontier}a).

\paragraph{Quantitative Comparison.}
At matched GenEval (0.685), the teacher's guidance sweep reaches FID 17.8 and LPIPS 0.669, versus 15.08 and 0.711 for our four-step student, indicating that weaker guidance alone does not explain its realism and diversity gains.
No single component accounts for this gain: removing any loss component raises FID above the targets', and only removing repulsion or private completions drops LPIPS below theirs (\cref{tab:ablate}), as these spread first-step layouts and complete each from the student's own state.
The student's GenEval instead settles at its routed targets' level, as target inheritance predicts (\cref{sec:inherit}).
SwD, $\pi$-Flow, and DMD2 exceed our GenEval while trailing in both FID and LPIPS (\cref{fig:signal}c).
Sampled with our schedule, DMD2 reaches nearly the same FID and LPIPS as with its own, so the schedule does not explain these gaps.
Held-out COCO FID-10k also favors ours over $\pi$-Flow, DMD2, DP-DMD, DMD, and RTDMD (supplement).
On GenEval prompts, it leads all students on LPIPS and DreamSim and teacher-only students on Vendi (Flash Diffusion leads narrowly), though it falls slightly short of the CFG 3.5 teacher there while exceeding it on COCO.

\subsection{Analysis of Training Signal}
\label{sec:exp_signal}

Target selection and the matching objective prove complementary: routing helps far more with our loss than with DMD.
With targets held fixed, our loss improves FID and diversity over DMD on all five target sets and over Teacher-Feature Drifting and $\pi$-Flow under identical routed targets. It also reaches most of its FID gain within 100 updates and costs fewer GPU-hours than DMD2.

\paragraph{Matching Objective under Fixed Targets (\cref{tab:objective}).}
Relative to strict targets, routing reduces FID by 6.80 with our loss (21.88 to 15.08), versus 1.10 with DMD (24.32 to 23.22).
It also improves our LPIPS (0.659 to 0.711), with comparable GenEval (0.679 to 0.685).
The larger FID gain with our loss supports complementarity between selection and matching: routing alone under DMD does not recover the performance of their combination.
Our loss improves FID and LPIPS across all five target sets, including the four configurations without learned selection.
GenEval improves slightly under strict and random targets, stays within run-to-run variation under routed targets, and decreases under plain-CFG and free targets, so routing keeps the realism and diversity gains without their composition cost.
This comparison is not compute-matched. \Cref{tab:main} instead reports full baseline systems at official settings.

To isolate the matching loss from its closest drifting-style counterpart, we compare with Teacher-Feature Drifting (TFD)~\cite{tfdrift2026} using the same initialization, routed targets, teacher features, 500 updates, and three seeds, retaining its anchor-margin loss and multi-layer features and testing four temperature/margin-weight settings.
TFD reaches FID 19.57, LPIPS 0.664, and GenEval 0.688, versus 15.08, 0.711, and 0.685 for \ours.
Under strict targets, TFD reaches FID 23.41 versus our 21.88; routing therefore improves TFD by 3.84 FID, compared with 6.80 for our field and 1.10 for DMD.
Applying our selector to $\pi$-Flow's teacher guidance with its recipe otherwise unchanged yields FID 17.46, LPIPS 0.686, and GenEval 0.689; \ours retains lower FID (15.08) and higher diversity (0.711), with GenEval 0.685, indicating gains beyond target routing alone.

\paragraph{Training Speed.}
Most of the FID gain occurs within the first 100 updates. Continued DMD does not lower FID over 500 updates (\cref{fig:frontier}b).
FID and LPIPS peak near 300 updates while GenEval dips and then recovers. \Cref{tab:main} reports the predetermined 500-update endpoint, not the best checkpoint.
Training remains stable beyond the fixed endpoint: continued to 3{,}000 updates (three runs), FID, LPIPS, and GenEval stay within 0.22, 0.015, and 0.013 of their 500-update values, ending still better than the routed targets in FID and LPIPS and roughly matching them in GenEval.

\paragraph{Training Cost.}
Steady-state H100 GPU-hours (iteration time $\times$ iterations $\times$ GPUs) are 95.9 for \ours (39.8 initialization + 56.1 post-training) and 149.0 for DMD2's full 20k-iteration run from the teacher, excluding startup, checkpointing, preemption reruns, and DMD2/Flash data preparation.
Of the other students, four cost less and two more, with per-method costs in the supplement.

\paragraph{Seed and Set Level Agreement.}
Within a GenEval prompt, the student accuracy gap between seeds where the teacher succeeds and fails is much larger for \ours than for DMD (\cref{fig:signal}d): the student follows individual targets, failures included. The gap to DMD is significant (paired difference 0.14, 95\% CI [0.05, 0.22]).
At the set level, the field's mean norm (\cref{eq:field}, without seed bonus) falls from 0.104 to 0.065 over training, near held-out target samples (0.054) and below the other configuration's (0.087).

\subsection{Target Selection}
\label{sec:exp_selection}

Varying only which prompts receive free targets shifts the composition--diversity trade-off (\cref{sec:inherit}). At the extreme, free-only targets maximize diversity but minimize GenEval (\cref{tab:objective}).
The selector assigns free targets to approximately 20.61\% of training prompts, an emergent allocation.
It selects free targets for 23.9\% of COCO evaluation captions and 16.4\% of GenEval prompts, using both configurations within each benchmark and arguing against a simple per-benchmark switch.
Compared with random 20\% allocation, selection raises mean student GenEval and lowers FID, at a small LPIPS cost (\cref{tab:objective}).

\subsection{Generalization Across Generative Models}
\label{sec:exp_general}

\begin{table}[t]
\caption{\textbf{Generalization to other generative models.}
One-step class-conditional ImageNet and four-step Qwen-Image students; ImageNet uses one target configuration.
Diversity: recall or K$=$4 LPIPS; fidelity: Inception Score (IS) or GenEval.}
\label{tab:general}
\newcommand{\metricrow}[3]{ & \textcolor{muted}{\scriptsize #1} & \textcolor{muted}{\scriptsize #2} & \textcolor{muted}{\scriptsize #3} \\}
\centering\small
\setlength{\tabcolsep}{8.6pt}
\renewcommand{\arraystretch}{1.0}
\scalebox{0.92}{\begin{tabular}{l ccc}
\toprule
Method & FID$\downarrow$ & Diversity$\uparrow$ & Fidelity$\uparrow$ \\
\midrule
\grouprow{4}{ImageNet \mbox{$256\times256$}, SiT-XL/2 + REPA, 1 NFE}
\metricrow{FID-50k}{Recall}{IS}
\textcolor{muted}{Teacher}       & \textcolor{muted}{1.51} & \textcolor{muted}{0.659} & \textcolor{muted}{274.0} \\
Initialization                  & 2.41 & 0.642 & 221.0 \\
\rowcolor{oursbg}
+ Imprint Learning                         & \textbf{1.67} & \textbf{0.649} & \textbf{254.6} \\
\midrule
\grouprow{4}{Qwen-Image 20B, \mbox{$1024\times1024$}, 4 NFE}
\metricrow{FID-10k}{LPIPS}{GenEval}
\textcolor{muted}{Teacher}       & \textcolor{muted}{31.70} & \textcolor{muted}{0.595} & \textcolor{muted}{0.871} \\
Initialization (Flash)          & 35.38 & 0.463 & \textbf{0.875} \\
\rowcolor{oursbg}
+ Imprint Learning         & \textbf{32.36} & \textbf{0.552} & 0.873 \\
\bottomrule
\end{tabular}}
\end{table}

The post-training is not tied to our initialization (\cref{fig:signal}a,\,b): applied for 500 updates to DMD2$^\star$ (sampled with our schedule) and Flash Diffusion$^\star$, it lowers FID by 1.98 and 3.39 and raises COCO LPIPS by 0.010 and 0.095. GenEval is preserved for DMD2 and rises by 0.056 for Flash Diffusion, toward the routed targets' 0.684.
The three students start 5.35 FID apart and end within 1.74 of one another, near the routed targets' 16.64. Thus, the outcome depends mainly on the targets and loss, not on the starting student.

The same post-training improves all three metrics for a one-step SiT-XL/2 + REPA student on ImageNet \mbox{$256\times256$}, reaching an FID close to the teacher's (\cref{tab:general}).
For the four-step Qwen-Image-Flash student~\cite{qwenflash2026,qwenimage2025} (20B, \mbox{$1024\times1024$}), 500 updates improve FID and diversity while preserving GenEval.

\begin{table}[t]
\caption{\textbf{Ablation of main components.}
Means over three repetitions with shared initialization and 500 updates.}
\label{tab:ablate}
\centering\footnotesize
\setlength{\tabcolsep}{3.4pt}
\renewcommand{\arraystretch}{1.0}
\begin{tabular}{l cccc}
\toprule
Variant & FID-30k$\downarrow$ & CLIP$\uparrow$ & LPIPS$\uparrow$ & GenEval$\uparrow$ \\
\midrule
\rowcolor{oursbg}
Full method                    & 15.08 & 27.13 & 0.711 & 0.685 \\
\midrule
\multicolumn{5}{l}{\textcolor{muted}{\footnotesize\textit{Ablate:}}} \\[-1pt]
repulsion                      & 34.93 & 26.54 & 0.605 & 0.504 \\
seed coupling                  & 17.56 & 27.06 & 0.698 & 0.661 \\
leave-one-out                  & 18.32 & 26.93 & 0.721 & 0.642 \\
target selection              & 21.88 & 27.03 & 0.659 & 0.679 \\
private completions            & 16.82 & 26.91 & 0.684 & 0.643 \\
rollout measurement            & 18.12 & 26.73 & 0.702 & 0.680 \\
\bottomrule
\end{tabular}
\end{table}

\begin{table}[t]
\caption{\textbf{Matching objective under fixed targets.}
Means over three repetitions with shared initialization, targets, and our \mbox{$512\times512$} sampling schedule; pairwise bests are \textbf{bold}. Our loss uses 500 updates; DMD-loss results are measured at convergence.}
\label{tab:objective}
\centering\footnotesize
\setlength{\tabcolsep}{2.2pt}
\renewcommand{\arraystretch}{1.0}
\begin{tabular}{l ccc ccc}
\toprule
 & \multicolumn{3}{c}{DMD loss} & \multicolumn{3}{c}{Our loss} \\
\cmidrule(lr){2-4}\cmidrule(l){5-7}
Targets & FID$\downarrow$ & LPIPS$\uparrow$ & GenEval$\uparrow$ & FID$\downarrow$ & LPIPS$\uparrow$ & GenEval$\uparrow$ \\
\midrule
Plain CFG 3.5    & 22.98 & 0.658 & \textbf{0.668} & \textbf{16.24} & \textbf{0.682} & 0.651 \\
Strict           & 24.32 & 0.561 & 0.668 & \textbf{21.88} &\textbf{0.659} & \textbf{0.679} \\
Random 20\%      & 22.17 & 0.557 & 0.643 & \textbf{17.34} & \textbf{0.720} & \textbf{0.653} \\
Free             & 18.74 & 0.737 & \textbf{0.592} & \textbf{15.89} & \textbf{0.760} & 0.508 \\
Routed             & 23.22 & 0.583 & \textbf{0.687} & \textbf{15.08} & \textbf{0.711} & 0.685 \\
\bottomrule
\end{tabular}
\end{table}

\subsection{Ablations}
\label{sec:exp_ablation}

With the same routed targets, initialization, teacher features, and 500 updates, direct same-seed regression ($V_i=p_i-f_i$ at the first step, without repulsion or Sinkhorn balancing) yields FID 21.42, CLIP 26.92, LPIPS 0.666, and GenEval 0.664, worse than the full method on all four metrics and showing that pairwise copying alone does not recover its gains.
In \cref{tab:ablate}, removing repulsion degrades every metric: attraction alone does not cover the targets.
Removing rollout measurement worsens FID and CLIP, supporting a field measured on completed samples.
Removing the finite-sample correction slightly increases LPIPS but worsens FID, GenEval, and CLIP: the correction trades a little diversity for realism and composition.
Without seed coupling, FID, CLIP, and LPIPS worsen, and the GenEval drop exceeds the observed run-to-run variation.
Seed agreement does not change significantly against the matched full-method run (0.13 vs.\ 0.14, a difference of 0.01 with 95\% CI [$-0.07$, 0.09]).
Removing private completions worsens FID (15.08 to 16.82), diversity, and GenEval. This supports sample-specific supervision for on-policy refinement.
\section{Discussion and Conclusion}
\label{sec:discussion}

We introduce \ours, which combines prompt-conditioned target selection with a coupled attraction field and private on-policy teacher completions.
We show that teacher-generated targets are a design choice, and the matching objective determines how much of their benefit a few-step student retains.
Our loss improves FID and diversity across all five target configurations. Moreover, routing reduces FID much more with our loss than DMD's loss.
This interaction supports designing supervision and matching together.
Using only the teacher and prompts after DMD initialization, the critic-free post-training achieves the best FID and COCO diversity among compared students, with transfer across models and scales.
It matches the routed targets' GenEval while preserving their diversity and improving FID at 5.2$\times$ lower latency.

While our objective pushes the Pareto frontier of image diversity and realism in fast, few-step generators, limitations include inherited teacher errors, the 0.023 GenEval drop from initialization, and a risk of over-dispersion, as removing the leave-one-out correction raises LPIPS but worsens FID and GenEval. We hope this approach enhances future work toward capturing the full richness of many-step teachers in few-step generators.

{
    \small
    \bibliographystyle{ieeenat_fullname}
    \bibliography{main}

\begin{thebibliography}{54}
\providecommand{\natexlab}[1]{#1}
\providecommand{\url}[1]{\texttt{#1}}
\expandafter\ifx\csname urlstyle\endcsname\relax
  \providecommand{\doi}[1]{doi: #1}\else
  \providecommand{\doi}{doi: \begingroup \urlstyle{rm}\Url}\fi

\bibitem[Chadebec et~al.(2025)Chadebec, Tasar, Benaroche, and
  Aubin]{chadebec2025flash}
Cl{\'e}ment Chadebec, Onur Tasar, Eyal Benaroche, and Benjamin Aubin.
\newblock {Flash Diffusion}: Accelerating any conditional diffusion model for
  few steps image generation.
\newblock In \emph{AAAI Conference on Artificial Intelligence (AAAI)}, 2025.

\bibitem[Chen et~al.(2026)Chen, Zhang, Tan, Guibas, Wetzstein, and
  Bi]{piflow2025}
Hansheng Chen, Kai Zhang, Hao Tan, Leonidas Guibas, Gordon Wetzstein, and Sai
  Bi.
\newblock {pi-Flow}: Policy-based few-step generation via imitation
  distillation.
\newblock In \emph{International Conference on Learning Representations
  (ICLR)}, 2026.

\bibitem[Cuturi(2013)]{cuturi2013sinkhorn}
Marco Cuturi.
\newblock {Sinkhorn} distances: Lightspeed computation of optimal transport.
\newblock In \emph{Advances in Neural Information Processing Systems
  (NeurIPS)}, 2013.

\bibitem[Deng et~al.(2026)Deng, Li, Li, Du, and He]{drifting2026}
Mingyang Deng, He Li, Tianhong Li, Yilun Du, and Kaiming He.
\newblock Generative modeling via drifting.
\newblock \emph{arXiv preprint arXiv:2602.04770}, 2026.

\bibitem[Esser et~al.(2024)Esser, Kulal, Blattmann, Entezari, M{\"u}ller,
  Saini, Levi, Lorenz, Sauer, Boesel, Podell, Dockhorn, English, and
  Rombach]{esser2024sd3}
Patrick Esser, Sumith Kulal, Andreas Blattmann, Rahim Entezari, Jonas
  M{\"u}ller, Harry Saini, Yam Levi, Dominik Lorenz, Axel Sauer, Frederic
  Boesel, Dustin Podell, Tim Dockhorn, Zion English, and Robin Rombach.
\newblock Scaling rectified flow transformers for high-resolution image
  synthesis.
\newblock In \emph{International Conference on Machine Learning (ICML)}, 2024.

\bibitem[Friedman and Dieng(2023)]{friedman2023vendi}
Dan Friedman and Adji~Bousso Dieng.
\newblock The {Vendi} score: A diversity evaluation metric for machine
  learning.
\newblock \emph{Transactions on Machine Learning Research}, 2023.

\bibitem[Fu et~al.(2023)Fu, Tamir, Sundaram, Chai, Zhang, Dekel, and
  Isola]{fu2023dreamsim}
Stephanie Fu, Netanel Tamir, Shobhita Sundaram, Lucy Chai, Richard Zhang, Tali
  Dekel, and Phillip Isola.
\newblock {DreamSim}: Learning new dimensions of human visual similarity using
  synthetic data.
\newblock In \emph{Advances in Neural Information Processing Systems}, 2023.

\bibitem[Ghosh et~al.(2023)Ghosh, Hajishirzi, and Schmidt]{ghosh2023geneval}
Dhruba Ghosh, Hanna Hajishirzi, and Ludwig Schmidt.
\newblock {GenEval}: An object-focused framework for evaluating text-to-image
  alignment.
\newblock In \emph{Advances in Neural Information Processing Systems (NeurIPS),
  Datasets and Benchmarks Track}, 2023.

\bibitem[Gretton et~al.(2012)Gretton, Borgwardt, Rasch, Sch{\"o}lkopf, and
  Smola]{gretton2012mmd}
Arthur Gretton, Karsten~M. Borgwardt, Malte~J. Rasch, Bernhard Sch{\"o}lkopf,
  and Alexander Smola.
\newblock A kernel two-sample test.
\newblock \emph{Journal of Machine Learning Research}, 13:\penalty0 723--773,
  2012.

\bibitem[Han et~al.(2026)Han, Zhang, and Wang]{cdg2026}
Shilong Han, Yuming Zhang, and Hongxia Wang.
\newblock Guiding diffusion models with semantically degraded conditions.
\newblock In \emph{IEEE/CVF Conference on Computer Vision and Pattern
  Recognition (CVPR)}, 2026.

\bibitem[He et~al.(2026)He, Khangaonkar, Pirsiavash, Bai, and
  Kolouri]{sinkhorndrift2026}
Ping He, Om Khangaonkar, Hamed Pirsiavash, Yikun Bai, and Soheil Kolouri.
\newblock {Sinkhorn}-drifting generative models.
\newblock \emph{arXiv preprint arXiv:2603.12366}, 2026.

\bibitem[Hessel et~al.(2021)Hessel, Holtzman, Forbes, Le~Bras, and
  Choi]{hessel2021clipscore}
Jack Hessel, Ari Holtzman, Maxwell Forbes, Ronan Le~Bras, and Yejin Choi.
\newblock {CLIPScore}: A reference-free evaluation metric for image captioning.
\newblock In \emph{Conference on Empirical Methods in Natural Language
  Processing (EMNLP)}, 2021.

\bibitem[Heusel et~al.(2017)Heusel, Ramsauer, Unterthiner, Nessler, and
  Hochreiter]{heusel2017fid}
Martin Heusel, Hubert Ramsauer, Thomas Unterthiner, Bernhard Nessler, and Sepp
  Hochreiter.
\newblock {GANs} trained by a two time-scale update rule converge to a local
  {Nash} equilibrium.
\newblock In \emph{Advances in Neural Information Processing Systems
  (NeurIPS)}, 2017.

\bibitem[Ho and Salimans(2022)]{ho2022cfg}
Jonathan Ho and Tim Salimans.
\newblock Classifier-free diffusion guidance.
\newblock \emph{arXiv preprint arXiv:2207.12598}, 2022.

\bibitem[Hu et~al.(2024)Hu, Wang, Fang, Fu, Cheng, and Yu]{hu2024ella}
Xiwei Hu, Rui Wang, Yixiao Fang, Bin Fu, Pei Cheng, and Gang Yu.
\newblock {ELLA}: Equip diffusion models with {LLM} for enhanced semantic
  alignment.
\newblock \emph{arXiv preprint arXiv:2403.05135}, 2024.

\bibitem[Huang et~al.(2025)Huang, Li, He, Zhou, and Shechtman]{selfforcing2025}
Xun Huang, Zhengqi Li, Guande He, Mingyuan Zhou, and Eli Shechtman.
\newblock {Self Forcing}: Bridging the train-test gap in autoregressive video
  diffusion.
\newblock In \emph{Advances in Neural Information Processing Systems
  (NeurIPS)}, 2025.

\bibitem[Huang et~al.(2026)Huang, Zhou, Wang, Zhang, Zhang, and
  Pang]{rtdmd2026}
Yushi Huang, Xiangxin Zhou, Ruoyu Wang, Chi Zhang, Jun Zhang, and Tianyu Pang.
\newblock Reinforcing few-step generators via reward-tilted distribution
  matching.
\newblock \emph{arXiv preprint arXiv:2605.26108}, 2026.

\bibitem[{jackyhate}(2024)]{t2i2m}
{jackyhate}.
\newblock {text-to-image-2M}.
\newblock \url{https://huggingface.co/datasets/jackyhate/text-to-image-2M},
  2024.
\newblock Hugging Face dataset.

\bibitem[Jiang et~al.(2026)Jiang, Liu, Wang, Wu, Li, Li, Jin, Lu, Li, Wang,
  Hoi, Gao, and Yang]{dmdr2025}
Dengyang Jiang, Dongyang Liu, Zanyi Wang, Qilong Wu, Liuzhuozheng Li,
  Hengzhuang Li, Xin Jin, Changsheng Lu, Zhen Li, Mengmeng Wang, Steven Hoi,
  Peng Gao, and Harry Yang.
\newblock Distribution matching distillation meets reinforcement learning.
\newblock In \emph{European Conference on Computer Vision (ECCV)}, 2026.

\bibitem[Kirstain et~al.(2023)Kirstain, Polyak, Singer, Matiana, Penna, and
  Levy]{kirstain2023pickapic}
Yuval Kirstain, Adam Polyak, Uriel Singer, Shahbuland Matiana, Joe Penna, and
  Omer Levy.
\newblock Pick-a-pic: An open dataset of user preferences for text-to-image
  generation.
\newblock In \emph{Advances in Neural Information Processing Systems
  (NeurIPS)}, 2023.

\bibitem[Kynk{\"a}{\"a}nniemi et~al.(2019)Kynk{\"a}{\"a}nniemi, Karras, Laine,
  Lehtinen, and Aila]{kynkaanniemi2019precision}
Tuomas Kynk{\"a}{\"a}nniemi, Tero Karras, Samuli Laine, Jaakko Lehtinen, and
  Timo Aila.
\newblock Improved precision and recall metric for assessing generative models.
\newblock In \emph{Advances in Neural Information Processing Systems
  (NeurIPS)}, 2019.

\bibitem[Kynk{\"a}{\"a}nniemi et~al.(2024)Kynk{\"a}{\"a}nniemi, Aittala,
  Karras, Laine, Aila, and Lehtinen]{kynkaanniemi2024interval}
Tuomas Kynk{\"a}{\"a}nniemi, Miika Aittala, Tero Karras, Samuli Laine, Timo
  Aila, and Jaakko Lehtinen.
\newblock Applying guidance in a limited interval improves sample and
  distribution quality in diffusion models.
\newblock In \emph{Advances in Neural Information Processing Systems
  (NeurIPS)}, 2024.

\bibitem[Li et~al.(2023)Li, Prabhudesai, Duggal, Brown, and
  Pathak]{li2023diffclassifier}
Alexander~C. Li, Mihir Prabhudesai, Shivam Duggal, Ellis Brown, and Deepak
  Pathak.
\newblock Your diffusion model is secretly a zero-shot classifier.
\newblock In \emph{IEEE/CVF International Conference on Computer Vision
  (ICCV)}, 2023.

\bibitem[Li et~al.(2026{\natexlab{a}})Li, Yang, Tan, Zhang, and
  Li]{textailor2026}
Binglei Li, Mengping Yang, Zhiyu Tan, Junping Zhang, and Hao Li.
\newblock {TexTailor}: Inference-time textual guidance tailoring for multimodal
  diffusion transformers.
\newblock In \emph{European Conference on Computer Vision (ECCV)},
  2026{\natexlab{a}}.

\bibitem[Li et~al.(2026{\natexlab{b}})Li, Wen, Qi, Wu, Chen, Zhou, Zhu, Wang,
  and Zhang]{onexdistill2026}
Haoyu Li, Tingyan Wen, Lin Qi, Zhe Wu, Yihuang Chen, Xing Zhou, Lifei Zhu,
  Xueqian Wang, and Kai Zhang.
\newblock {1.x-Distill}: Breaking the diversity, quality, and efficiency
  barrier in distribution matching distillation.
\newblock \emph{arXiv preprint arXiv:2604.04018}, 2026{\natexlab{b}}.

\bibitem[Lin et~al.(2014)Lin, Maire, Belongie, Hays, Perona, Ramanan,
  Doll{\'a}r, and Zitnick]{lin2014coco}
Tsung-Yi Lin, Michael Maire, Serge Belongie, James Hays, Pietro Perona, Deva
  Ramanan, Piotr Doll{\'a}r, and C.~Lawrence Zitnick.
\newblock {Microsoft COCO}: Common objects in context.
\newblock In \emph{European Conference on Computer Vision (ECCV)}, 2014.

\bibitem[Luo et~al.(2023)Luo, Tan, Huang, Li, and Zhao]{luo2023lcm}
Simian Luo, Yiqin Tan, Longbo Huang, Jian Li, and Hang Zhao.
\newblock Latent consistency models: Synthesizing high-resolution images with
  few-step inference.
\newblock \emph{arXiv preprint arXiv:2310.04378}, 2023.

\bibitem[{NVIDIA}(2026)]{qwenflash2026}
{NVIDIA}.
\newblock {Qwen-Image-Flash}.
\newblock \url{https://huggingface.co/nvidia/Qwen-Image-Flash}, 2026.
\newblock Four-step {DMD2} distillation of {Qwen-Image}; model card.

\bibitem[Oquab et~al.(2024)Oquab, Darcet, Moutakanni, Vo, Szafraniec, Khalidov,
  Fernandez, Haziza, Massa, El-Nouby, et~al.]{oquab2024dinov2}
Maxime Oquab, Timoth{\'e}e Darcet, Th{\'e}o Moutakanni, Huy Vo, Marc
  Szafraniec, Vasil Khalidov, Pierre Fernandez, Daniel Haziza, Francisco Massa,
  Alaaeldin El-Nouby, et~al.
\newblock {DINOv2}: Learning robust visual features without supervision.
\newblock \emph{Transactions on Machine Learning Research}, 2024.

\bibitem[Park et~al.(2026)Park, Kim, Du, Chen, and Han]{priming2026}
Woobin Park, Jaeyeon Kim, Yilun Du, Sitan Chen, and Bohyung Han.
\newblock Are we overthinking one-step generation?
\newblock \emph{arXiv preprint arXiv:2610.20331}, 2026.

\bibitem[Parmar et~al.(2022)Parmar, Zhang, and Zhu]{parmar2022cleanfid}
Gaurav Parmar, Richard Zhang, and Jun-Yan Zhu.
\newblock On aliased resizing and surprising subtleties in {GAN} evaluation.
\newblock In \emph{IEEE/CVF Conference on Computer Vision and Pattern
  Recognition (CVPR)}, 2022.

\bibitem[Radford et~al.(2021)Radford, Kim, Hallacy, Ramesh, Goh, Agarwal,
  Sastry, Askell, Mishkin, Clark, Krueger, and Sutskever]{radford2021clip}
Alec Radford, Jong~Wook Kim, Chris Hallacy, Aditya Ramesh, Gabriel Goh,
  Sandhini Agarwal, Girish Sastry, Amanda Askell, Pamela Mishkin, Jack Clark,
  Gretchen Krueger, and Ilya Sutskever.
\newblock Learning transferable visual models from natural language
  supervision.
\newblock In \emph{International Conference on Machine Learning (ICML)}, 2021.

\bibitem[Ross et~al.(2011)Ross, Gordon, and Bagnell]{ross2011dagger}
Stephane Ross, Geoffrey~J. Gordon, and J.~Andrew Bagnell.
\newblock A reduction of imitation learning and structured prediction to
  no-regret online learning.
\newblock In \emph{International Conference on Artificial Intelligence and
  Statistics (AISTATS)}, 2011.

\bibitem[Saharia et~al.(2022)Saharia, Chan, Saxena, Li, Whang, Denton,
  Ghasemipour, Ayan, Mahdavi, Lopes, Salimans, Ho, Fleet, and
  Norouzi]{saharia2022imagen}
Chitwan Saharia, William Chan, Saurabh Saxena, Lala Li, Jay Whang, Emily
  Denton, Seyed Kamyar~Seyed Ghasemipour, Burcu~Karagol Ayan, S.~Sara Mahdavi,
  Rapha~Gontijo Lopes, Tim Salimans, Jonathan Ho, David~J. Fleet, and Mohammad
  Norouzi.
\newblock Photorealistic text-to-image diffusion models with deep language
  understanding.
\newblock In \emph{Advances in Neural Information Processing Systems}, 2022.

\bibitem[Salimans and Ho(2022)]{salimans2022progressive}
Tim Salimans and Jonathan Ho.
\newblock Progressive distillation for fast sampling of diffusion models.
\newblock In \emph{International Conference on Learning Representations
  (ICLR)}, 2022.

\bibitem[Sauer et~al.(2024{\natexlab{a}})Sauer, Boesel, Dockhorn, Blattmann,
  Esser, and Rombach]{sauer2024ladd}
Axel Sauer, Frederic Boesel, Tim Dockhorn, Andreas Blattmann, Patrick Esser,
  and Robin Rombach.
\newblock Fast high-resolution image synthesis with latent adversarial
  diffusion distillation.
\newblock In \emph{SIGGRAPH Asia 2024 Conference Papers}, 2024{\natexlab{a}}.

\bibitem[Sauer et~al.(2024{\natexlab{b}})Sauer, Lorenz, Blattmann, and
  Rombach]{sauer2023add}
Axel Sauer, Dominik Lorenz, Andreas Blattmann, and Robin Rombach.
\newblock Adversarial diffusion distillation.
\newblock In \emph{European Conference on Computer Vision (ECCV)},
  2024{\natexlab{b}}.

\bibitem[Sim{\'e}oni et~al.(2025)Sim{\'e}oni, Vo, Seitzer, Baldassarre, Oquab,
  Jose, Khalidov, Szafraniec, Yi, Ramamonjisoa, Massa, Haziza, Wehrstedt, Wang,
  Darcet, Moutakanni, Sentana, Roberts, Vedaldi, Tolan, Brandt, Couprie,
  Mairal, J{\'e}gou, Labatut, and Bojanowski]{simeoni2025dinov3}
Oriane Sim{\'e}oni, Huy~V. Vo, Maximilian Seitzer, Federico Baldassarre, Maxime
  Oquab, Cijo Jose, Vasil Khalidov, Marc Szafraniec, Seungeun Yi, Micha{\"e}l
  Ramamonjisoa, Francisco Massa, Daniel Haziza, Luca Wehrstedt, Jianyuan Wang,
  Timoth{\'e}e Darcet, Th{\'e}o Moutakanni, Leonel Sentana, Claire Roberts,
  Andrea Vedaldi, Jamie Tolan, John Brandt, Camille Couprie, Julien Mairal,
  Herv{\'e} J{\'e}gou, Patrick Labatut, and Piotr Bojanowski.
\newblock {DINOv3}.
\newblock \emph{arXiv preprint arXiv:2508.10104}, 2025.

\bibitem[Song et~al.(2023)Song, Dhariwal, Chen, and
  Sutskever]{song2023consistency}
Yang Song, Prafulla Dhariwal, Mark Chen, and Ilya Sutskever.
\newblock Consistency models.
\newblock In \emph{International Conference on Machine Learning (ICML)}, 2023.

\bibitem[Starodubcev et~al.(2025)Starodubcev, Drobyshevskiy, Kuznedelev,
  Babenko, and Baranchuk]{swd2025}
Nikita Starodubcev, Ilya Drobyshevskiy, Denis Kuznedelev, Artem Babenko, and
  Dmitry Baranchuk.
\newblock Scale-wise distillation of diffusion models.
\newblock \emph{arXiv preprint arXiv:2503.16397}, 2025.

\bibitem[Stein et~al.(2023)Stein, Cresswell, Hosseinzadeh, Sui, Ross,
  Villecroze, Liu, Caterini, Taylor, and Loaiza-Ganem]{stein2023exposing}
George Stein, Jesse~C. Cresswell, Rasa Hosseinzadeh, Yi Sui, Brendan~Leigh
  Ross, Valentin Villecroze, Zhaoyan Liu, Anthony~L. Caterini, J.~Eric~T.
  Taylor, and Gabriel Loaiza-Ganem.
\newblock Exposing flaws of generative model evaluation metrics and their
  unfair treatment of diffusion models.
\newblock In \emph{Advances in Neural Information Processing Systems
  (NeurIPS)}, 2023.

\bibitem[Wang et~al.(2026)Wang, Zhang, Zhang, Chao, Liang, Cheng, and
  Zhao]{ibflow2026}
Yiting Wang, Jingyi Zhang, Wenhu Zhang, Ke Chao, Yves Liang, Kun Cheng, and
  Kang Zhao.
\newblock {IB-Flow}: Information bottleneck-guided {CFG} distillation for
  few-step text-to-image generation.
\newblock \emph{arXiv preprint arXiv:2607.09133}, 2026.

\bibitem[Wu et~al.(2025)Wu, Li, Zhou, Lin, Gao, Yan, Yin, Bai,
  et~al.]{qwenimage2025}
Chenfei Wu, Jiahao Li, Jingren Zhou, Junyang Lin, Kaiyuan Gao, Kun Yan,
  Sheng-ming Yin, Shuai Bai, et~al.
\newblock {Qwen-Image} technical report.
\newblock \emph{arXiv preprint arXiv:2508.02324}, 2025.

\bibitem[Wu et~al.(2026)Wu, Li, Zhang, and Ma]{dpdmd2026}
Tianhe Wu, Ruibin Li, Lei Zhang, and Kede Ma.
\newblock Diversity-preserved distribution matching distillation for fast
  visual synthesis.
\newblock In \emph{International Conference on Machine Learning (ICML)}, 2026.

\bibitem[Wu et~al.(2023)Wu, Hao, Sun, Chen, Zhu, Zhao, and Li]{wu2023hpsv2}
Xiaoshi Wu, Yiming Hao, Keqiang Sun, Yixiong Chen, Feng Zhu, Rui Zhao, and
  Hongsheng Li.
\newblock Human preference score v2: A solid benchmark for evaluating human
  preferences of text-to-image synthesis.
\newblock \emph{arXiv preprint arXiv:2306.09341}, 2023.

\bibitem[Xie et~al.(2024)Xie, Xiao, Kingma, Hou, Wu, Murphy, Salimans, Poole,
  and Gao]{xie2024emd}
Sirui Xie, Zhisheng Xiao, Diederik~P. Kingma, Tingbo Hou, Ying~Nian Wu,
  Kevin~Patrick Murphy, Tim Salimans, Ben Poole, and Ruiqi Gao.
\newblock {EM} distillation for one-step diffusion models.
\newblock In \emph{Advances in Neural Information Processing Systems
  (NeurIPS)}, 2024.

\bibitem[Xu et~al.(2025)Xu, Nie, and Vahdat]{xu2025fdistill}
Yilun Xu, Weili Nie, and Arash Vahdat.
\newblock One-step diffusion models with $f$-divergence distribution matching.
\newblock \emph{arXiv preprint arXiv:2502.15681}, 2025.

\bibitem[Yin et~al.(2024{\natexlab{a}})Yin, Gharbi, Park, Zhang, Shechtman,
  Durand, and Freeman]{yin2024dmd2}
Tianwei Yin, Micha{\"e}l Gharbi, Taesung Park, Richard Zhang, Eli Shechtman,
  Fredo Durand, and William~T. Freeman.
\newblock Improved distribution matching distillation for fast image synthesis.
\newblock In \emph{Advances in Neural Information Processing Systems
  (NeurIPS)}, 2024{\natexlab{a}}.

\bibitem[Yin et~al.(2024{\natexlab{b}})Yin, Gharbi, Zhang, Shechtman, Durand,
  Freeman, and Park]{yin2024dmd}
Tianwei Yin, Micha{\"e}l Gharbi, Richard Zhang, Eli Shechtman, Fredo Durand,
  William~T. Freeman, and Taesung Park.
\newblock One-step diffusion with distribution matching distillation.
\newblock In \emph{IEEE/CVF Conference on Computer Vision and Pattern
  Recognition (CVPR)}, 2024{\natexlab{b}}.

\bibitem[Yu et~al.(2022)Yu, Xu, Koh, Luong, Baid, Wang, Vasudevan, Ku, Yang,
  Ayan, Hutchinson, Han, Parekh, Li, Zhang, Baldridge, and Wu]{yu2022parti}
Jiahui Yu, Yuanzhong Xu, Jing~Yu Koh, Thang Luong, Gunjan Baid, Zirui Wang,
  Vijay Vasudevan, Alexander Ku, Yinfei Yang, Burcu~Karagol Ayan, Ben
  Hutchinson, Wei Han, Zarana Parekh, Xin Li, Han Zhang, Jason Baldridge, and
  Yonghui Wu.
\newblock Scaling autoregressive models for content-rich text-to-image
  generation.
\newblock \emph{Transactions on Machine Learning Research}, 2022.

\bibitem[Zhang et~al.(2018)Zhang, Isola, Efros, Shechtman, and
  Wang]{zhang2018lpips}
Richard Zhang, Phillip Isola, Alexei~A. Efros, Eli Shechtman, and Oliver Wang.
\newblock The unreasonable effectiveness of deep features as a perceptual
  metric.
\newblock In \emph{IEEE/CVF Conference on Computer Vision and Pattern
  Recognition (CVPR)}, 2018.

\bibitem[Zhang et~al.(2026)Zhang, Li, Yu, Ma, Zha, Yang, Wang, Tang, Li, Huang,
  and Duan]{tfdrift2026}
Yuan Zhang, Chenyi Li, Haodong Yu, Guoqing Ma, Jiajun Zha, Yuanming Yang, Bo
  Wang, Wei Tang, Wenbo Li, Haoyang Huang, and Nan Duan.
\newblock Teacher-feature drifting: One-step diffusion distillation with
  pretrained diffusion representations.
\newblock \emph{arXiv preprint arXiv:2605.07327}, 2026.

\bibitem[Zhou et~al.(2024)Zhou, Zheng, Wang, Yin, and Huang]{zhou2024sid}
Mingyuan Zhou, Huangjie Zheng, Zhendong Wang, Mingzhang Yin, and Hai Huang.
\newblock {Score identity Distillation}: Exponentially fast distillation of
  pretrained diffusion models for one-step generation.
\newblock In \emph{International Conference on Machine Learning (ICML)}, 2024.

\bibitem[Zhou et~al.(2025)Zhou, Gu, Zheng, Song, He, Zhang, Hu, and
  Yang]{sidadv2025}
Mingyuan Zhou, Yi Gu, Huangjie Zheng, Liangchen Song, Guande He, Yizhe Zhang,
  Wenze Hu, and Yinfei Yang.
\newblock Score distillation of flow matching models.
\newblock \emph{arXiv preprint arXiv:2509.25127}, 2025.

\end{thebibliography}
}

\renewcommand{\theHtable}{S\arabic{table}}
\renewcommand{\theHfigure}{S\arabic{figure}}
\renewcommand{\theHequation}{S\arabic{equation}}
\providecommand{\theHalgorithm}{}\renewcommand{\theHalgorithm}{S\arabic{algorithm}}
\makeatletter\providecommand{\theHALG@line}{}\renewcommand{\theHALG@line}{S\arabic{ALG@line}}\makeatother
\maketitlesupplementary
\appendix
\setcounter{table}{0}\renewcommand{\thetable}{S\arabic{table}}
\setcounter{figure}{0}\renewcommand{\thefigure}{S\arabic{figure}}
\setcounter{algorithm}{0}\renewcommand{\thealgorithm}{S\arabic{algorithm}}
\setcounter{equation}{0}\renewcommand{\theequation}{S\arabic{equation}}
\providecolor{grouptext}{gray}{0.25}
\renewcommand{\grouprow}[2]{\multicolumn{#1}{@{}l}{\textit{\textcolor{grouptext}{#2}}}\\[1pt]}

We provide the implementation details and hyperparameters of \ours (\cref{sec:supp_impl}), the held-out
evaluations (\cref{sec:supp_heldout}), preference scores (\cref{sec:supp_pref}), diversity under the protocols of prior work (\cref{sec:supp_div}),
\ours applied to other students (\cref{sec:supp_plug}), per-method training cost (\cref{sec:supp_cost}), and additional
qualitative results (\cref{sec:supp_qual}).
Table, figure, section, and equation numbers without the prefix S refer to the main paper.
Models, checkpoints, and sampling settings are those of \MainTab{} throughout, unless stated otherwise.

\section{Additional Implementation Details}
\label{sec:supp_impl}

\paragraph{Teacher sampling.}
$T_s(u,\sigma;c)$ integrates the teacher from $u$ on a fixed 25-step Euler grid; plain CFG 3.5 uses 50 network
evaluations.
The teacher predicts the velocity $v_T(x_\sigma,\sigma,c)$ at $x_\sigma=(1-\sigma)x_0+\sigma\epsilon$.

\paragraph{Initialization.}
The shared DMD initialization of \MainSecPrelim{} starts from the teacher and runs 500 updates of the DMD
loss~\cite{yin2024dmd2} with DMDR's dynamic guidance and renoising~\cite{dmdr2025} on the post-training captions.
Through initialization, the real score represents the teacher at CFG 3.5, and the fake score adds a rank-64 LoRA on all linear layers, applied at scale 2
and updated five times per student update.
Dynamic guidance also applies this LoRA to the real score, at a scale decaying from 0.5 to 0 on a cosine schedule over
the 500 updates.
Dynamic renoising draws the noise level of the DMD and fake-score losses from $\mathrm{Beta}(a,b)$, with $(a,b)$
annealed from $(4,1.5)$ to $(1,1)$ on the same schedule.
The student takes four unguided steps on the default schedule $(1,0.79,0.49,0.0056)$ with backward simulation,
supervising a uniformly drawn step.
Each update uses 512 prompts, with AdamW at learning rate
$5\times10^{-6}$ for both networks and the other optimizer settings given below.

\paragraph{Teacher sampling configurations.}
Both configurations in $\menu$ use CFG 4.5 and condition-degraded negatives~\cite{cdg2026}.
$s_{\mathrm{strict}}$ applies interval guidance~\cite{kynkaanniemi2024interval} on $\sigma\in[0.22,0.96]$ and scales
text states by $\lambda{=}1.5$ for $\sigma\ge0.6$~\cite{textailor2026}; $s_{\mathrm{free}}$ guides only on
$\sigma\in[0.22,0.84]$.

\paragraph{Prompt fit.}
The prompt-fit statistic of \MainSecPick{} is
\begin{equation}
\begin{aligned}
  F(y)=\E_{\sigma,\epsilon}\Big[&\big\|v_T(y_\sigma,\sigma,\varnothing)-(\epsilon-y)\big\|^2\\
  &-\big\|v_T(y_\sigma,\sigma,c)-(\epsilon-y)\big\|^2\Big],
\end{aligned}
\end{equation}
with $y_\sigma=(1-\sigma)y+\sigma\epsilon$, $\varnothing$ the empty prompt, $\sigma\in\{0.3,0.5,0.7\}$, and $\epsilon$
shared across configurations.
Teacher GenEval across the five strict/free assignments of \MainFigInherit{} spans 0.561--0.727.

\paragraph{Exploration.}
One in four training prompts receives an exploration set, which renders every $s\in\menu$ from $K{=}16$ shared seeds.

\paragraph{Selection statistics and selector.}
A replay buffer stores raw $D(s,c)$ and set means $F(s,c),R(s,c)$ for the latest 4{,}096 exploration sets.
For $M\in\{R,F,D\}$, $z_M(s,c)=(M(s,c)-\bar M(c))/a_M$, where $\bar M(c)=|\menu|^{-1}\sum_sM(s,c)$ and $a_M>0$ is the
cumulative mean absolute centered statistic over exploration labels from all training devices, preserving relative
gain magnitudes.
The selector $f_\psi$ is a width-256, two-layer MLP on layer-normalized pooled prompt embeddings, with a
zero-initialized output layer predicting each $\hat z_M(s,c)$.
After each micro-batch, four Adam steps (learning rate $10^{-3}$, batch 64) minimize squared error to replay labels
rescaled by the current $a_M$.
Until 32 exploration labels are available, all prompts use strict targets.

\begin{algorithm}[t]
\caption{Update field and loss for single prompt.}
\label{alg:supp_field}
\footnotesize
\begin{algorithmic}[1]
\Require final samples $x_i$; predictions $\hat x_{0,i}$ at steps $k_i$; targets $y_j$; private completions $y'_i$;
  negatives $\tilde x_\ell$; other prompts' final-sample features $f^\times_\ell$
\State $\mathcal L\gets0$
\For{$\sigma_\phi\in\Sigma_\phi$}
  \State Re-noise all inputs at $\sigma_\phi$; pool teacher features $\phi$:
  \Statex \hspace{2.5em}$f_i\gets\phi(x_i)$,\; $h_i\gets\phi(\hat x_{0,i})$,\;
    $p_j\gets\phi(y_j)$,
  \Statex \hspace{2.5em}$p'_i\gets\phi(y'_i)$,\; $n_\ell\gets\phi(\tilde x_\ell)$
  \For{$\tau\in\mathcal T$}
    \State $\bar W_{i\cdot}\gets\operatorname{softmax}_j(-\|f_i-p_j\|/\tau+b\,\mathbf 1[i{=}j])$
      \Comment{\MainEqAttr}
    \State $W\gets$ one Sinkhorn sweep on $\bar W$, then row normalization
    \State $A_i\gets\sum_jW_{ij}p_j-f_i$ \Comment{attraction}
    \State $P\gets$ log-domain Sinkhorn on $\exp(-\|f_i-n_\ell\|/\tau)$
    \State $R_i\gets\sum_\ell P_{i\ell}n_\ell-f_i$ \Comment{repulsion}
    \State $S_{i\cdot}\gets\operatorname{softmax}_\ell(-\|f_i-f^\times_\ell\|/\tau)$
    \State $R_i^\times\gets\sum_\ell S_{i\ell}f^\times_\ell-f_i$ \Comment{cross-prompt}
    \State $V_i\gets A_i-(1-\beta-W_{ii})R_i-\beta R_i^\times$ \textbf{if} $k_i=0$ \Comment{\MainEqField}
    \State $V_i\gets p'_i-f_i$ \textbf{if} $k_i\ge1$ \Comment{on-policy}
    \State $\mathcal L\gets\mathcal L+\sum_i\|h_i-\sg(h_i+V_i)\|^2$ \Comment{\MainEqLoss}
  \EndFor
\EndFor
\State \Return $\mathcal L$ \Comment{gradients flow through $h_i$ only}
\end{algorithmic}
\end{algorithm}

\paragraph{Matching features and transport.}
Features are taken from teacher block 12 on inputs re-noised at $\sigma_\phi\in\Sigma_\phi=\{0.6,0.25\}$ and pooled
over a $\{1,2,4\}$ spatial pyramid: $f_i=\phi_{\sigma_\phi}(x_i)$, $h_i=\phi_{\sigma_\phi}(\hat x_{0,i})$,
$p_j=\phi_{\sigma_\phi}(y_j)$.
Attraction uses one Sinkhorn sweep; repulsion uses ten log-domain Sinkhorn sweeps to approximate a unit-row,
equal-reference-mass plan.
Cross-prompt guidance uses the final-sample features of the other three prompts of the micro-batch.
Same-seed bonus $b=3$, cross-prompt weight $\beta=0.2$, $K=K'=16$, temperatures $\mathcal T=\{0.02,0.05,0.2\}$.
\cref{alg:supp_field} details the field and loss step of \MainAlg{} for a single text prompt.

\paragraph{Composition-aware denoising schedule.}
We train and sample with $\sigma=(1,0.93,0.79,0.49)$, which moves the near-identity last step of the default
$(1,0.79,0.49,0.0056)$ into the composition range $\sigma\gtrsim0.84$, so strict completions at $k_i{=}1$ start within
guidance and can still correct composition.

\paragraph{Optimization.}
Post-training runs 500 updates at $512\times512$ resolution on H100 GPUs.
A singular update uses 16 prompts with 16 samples each per micro-batch.
We use AdamW (learning rate $5\times10^{-6}$, $\beta=(0.9,0.999)$, weight decay 0.01), gradient clipping at norm 1.0,
and bfloat16 mixed precision.

\section{Held-Out Prompts}
\label{sec:supp_heldout}

\begin{table}[t]
\centering
\footnotesize
\setlength{\tabcolsep}{4.2pt}
\begin{tabular}{@{}lcccc@{}}
\toprule
 & \multicolumn{3}{c}{Fresh COCO captions} & \\
\cmidrule(lr){2-4}
Method & FID-10k$\downarrow$ & CLIP$\uparrow$ & LPIPS$\uparrow$ & DPG$\uparrow$ \\
\midrule
\textcolor{muted}{Teacher (CFG 3.5)} & \textcolor{muted}{16.71} & \textcolor{muted}{26.58} & \textcolor{muted}{0.686} & \textcolor{muted}{83.60} \\
\midrule
DMD~\cite{yin2024dmd,yin2024dmd2}        & 25.79 & 26.45 & 0.644 & 84.36 \\
SwD~\cite{swd2025}                       & 26.61 & 26.17 & 0.587 & \textbf{85.26} \\
DP-DMD~\cite{dpdmd2026}                  & 23.65 & 26.60 & 0.653 & 82.77 \\
$\pi$-Flow~\cite{piflow2025}             & 19.51 & 26.39 & 0.657 & 84.48 \\
DMD2~\cite{yin2024dmd2}                  & 19.73 & 26.07 & 0.668 & 83.90 \\
RTDMD~\cite{rtdmd2026}                   & 32.04 & 26.99 & 0.635 & 85.18 \\
SiD-adv.~\cite{sidadv2025}               & 23.54 & 25.91 & 0.639 & 82.56 \\
Flash Diffusion~\cite{chadebec2025flash} & 22.18 & 26.43 & 0.595 & 78.94 \\
\midrule
\ours & \textbf{17.48} & \textbf{27.13} & \textbf{0.713} & 84.33 \\
\bottomrule
\end{tabular}
\caption{\textbf{Held-out prompts.} Models of \MainTab{} on 11{,}000 COCO-2014 captions and on
DPG-Bench~\cite{hu2024ella}, none of which was used in development. FID-10k and CLIP use 10{,}000 captions; LPIPS is
the mean pairwise distance over four samples for each of the other 1{,}000. FID-10k is not comparable in absolute value
with the FID-30k of \MainTab{}. \ours is the mean of three training runs. Student bests are \textbf{bold}.}
\label{tab:supp_heldout}
\end{table}

\MainTab{} evaluates on COCO-2014 validation captions and GenEval prompts, the two prompt sources that we also used
during development, although on disjoint sets (\MainSecSetup).
To test whether ordering of results holds elsewhere, we re-evaluate every model on prompts that no development run and no
earlier evaluation used.

\paragraph{Fresh COCO captions.}
We take the 123{,}287 captioned COCO-2014~\cite{lin2014coco} images and remove every image that appears in any
evaluation or development set of ours, every image whose caption equals a prompt already used, and repeated captions,
leaving 83{,}996.
We sample 11{,}000 of them uniformly with a fixed seed and take the first caption of each.
The first 10{,}000 captions give FID-10k, against the reference statistics of \MainTab{}, and CLIP, with one image
per caption.
The remaining 1{,}000 give the mean pairwise LPIPS over four samples per caption.
Generation code, checkpoints, and sampler settings are those of \MainTab{}.

\paragraph{DPG-Bench.}
DPG-Bench tests long, dense prompts that name several objects, attributes, and relations.
We generate four images for each of its 1{,}065 prompts and score them with the benchmark's evaluation code.

\paragraph{Results.}
\cref{tab:supp_heldout} reproduces \MainTab{}.
The nine students rank in exactly the same order as in \MainTab{} in FID, CLIP, and LPIPS diversity.
\ours has the lowest FID (17.48, against 19.51 for $\pi$-Flow, the best baseline), the highest CLIP score, and the
highest diversity.
It is the only student whose measured diversity exceeds that of its teacher.
FID-10k is higher than FID-30k for every model, by 1.6 to 2.4, because FID is biased upward on smaller samples, so the
two should not be compared with each other.
The margin over the best baseline is nevertheless similar: 2.28 in \MainTab{} and 2.03 here.

DPG-Bench measures a different dimension of generative performance. \ours is designed to preserve, rather than improve upon, the prompt alignment of its teacher-generated targets. Our method achieves a score of 84.33, slightly exceeding its teacher (83.60) and falling within a tightly clustered group of student models, eight of which differ by at most 2.7 points.
SwD and RTDMD score highest, and they are also the two students with the highest FID.
This matches GenEval in \MainTab{}, where \ours is again mid-range and SwD is again first.

\section{Preference Scores}
\label{sec:supp_pref}

\begin{table}[t]
\centering
\footnotesize
\setlength{\tabcolsep}{8pt}
\begin{tabular*}{0.82\columnwidth}{@{\extracolsep{\fill}}lcc@{}}
\toprule
Method & HPSv2$\uparrow$ & PickScore$\uparrow$ \\
\midrule
\grouprow{3}{Teacher only}
DMD             & 29.56 & 22.86 \\
SwD             & 30.30 & 23.17 \\
DP-DMD          & 28.60 & 22.60 \\
$\pi$-Flow      & 28.06 & 22.53 \\
\midrule
\grouprow{3}{Real images or rewards}
DMD2            & 28.63 & 22.69 \\
RTDMD$^\dagger$ & \textbf{34.33} & \textbf{23.89} \\
SiD-adv.        & 28.57 & 22.88 \\
Flash Diffusion & 26.58 & 22.32 \\
\midrule
\ours & 29.33 & 22.76 \\
\bottomrule
\end{tabular*}
\caption{\textbf{Preference predictors.} HPSv2~\cite{wu2023hpsv2} and PickScore~\cite{kirstain2023pickapic} on the
30{,}000 COCO-2014 images of \MainTab{} (cosine similarity $\times100$), with baselines grouped as in \MainTab{}.
$^\dagger$Official SD3.5 Medium recipe trains on both scores, among
other rewards. \ours is the mean of three training runs. Student bests are \textbf{bold}.}
\label{tab:supp_pref}
\end{table}

\begin{table*}[t]
\centering
\footnotesize
\setlength{\tabcolsep}{6pt}
\begin{tabular}{@{}lccccccc@{}}
\toprule
 & PartiPrompts & DrawBench & \multicolumn{2}{c}{80 detailed prompts} & \multicolumn{3}{c}{28 generic prompts} \\
 & 4 samples & 4 samples & \multicolumn{2}{c}{9 samples} & \multicolumn{3}{c}{16 samples} \\
\cmidrule(lr){2-2}\cmidrule(lr){3-3}\cmidrule(lr){4-5}\cmidrule(lr){6-8}
Method & LPIPS$\uparrow$ & LPIPS$\uparrow$ & DINOv3$\uparrow$ & CLIP$\uparrow$ & LPIPS$\uparrow$ & DINOv3$\uparrow$ & CLIP$\uparrow$ \\
\midrule
\textcolor{muted}{Teacher (CFG 3.5)} & \textcolor{muted}{0.691} & \textcolor{muted}{0.708} & \textcolor{muted}{0.169$^{\approx}$} & \textcolor{muted}{0.060} & \textcolor{muted}{0.679} & \textcolor{muted}{0.427$^{\approx}$} & \textcolor{muted}{0.143} \\
\midrule
DMD             & 0.614 & 0.610 & 0.114 & 0.049 & 0.618 & 0.304 & 0.108 \\
SwD             & 0.565 & 0.559 & 0.115 & 0.048 & 0.554 & 0.259 & 0.094 \\
DP-DMD          & 0.647 & 0.658 & 0.132 & 0.048 & 0.642 & 0.363 & 0.114 \\
$\pi$-Flow      & 0.638 & 0.642 & 0.149 & 0.053 & 0.643 & 0.367 & 0.123 \\
DMD2            & 0.650 & 0.652 & 0.159 & 0.059 & 0.654 & 0.363 & 0.121 \\
RTDMD           & 0.616 & 0.615 & 0.073 & 0.046 & 0.618 & 0.156 & 0.078 \\
SiD-adv.        & 0.633 & 0.649 & 0.138 & 0.056 & 0.635 & 0.313 & 0.109 \\
Flash Diffusion & 0.610 & 0.615 & 0.169$^{\approx}$ & 0.064 & 0.573 & 0.362 & 0.119 \\
\midrule
\ours & \textbf{0.725} & \textbf{0.743} & \textbf{0.178} & \textbf{0.069} & \textbf{0.717} & \textbf{0.426} & \textbf{0.158} \\
\bottomrule
\end{tabular}
\caption{\textbf{Diversity under the protocols of prior work.} LPIPS is the mean pairwise distance between the samples
of a prompt, as in DMD2~\cite{yin2024dmd2}. DINOv3 and CLIP are one minus the mean pairwise cosine similarity of
DINOv3 ViT-L/16~\cite{simeoni2025dinov3} and CLIP ViT-L/14~\cite{radford2021clip} image features, as in
DP-DMD~\cite{dpdmd2026}. Values are means over prompts, and every model uses the same noises. $^{\approx}$Not
significantly different from \ours in a paired bootstrap over prompts (95\% interval); every other teacher and
baseline entry is significantly lower. \ours is the average of three training runs. Student bests are \textbf{bold}.}
\label{tab:supp_div}
\end{table*}

\cref{tab:supp_pref} reports HPSv2 and PickScore on the images behind the FID-30k column of \MainTab{}.
Both are learned predictors of human preference that score one image at a time.

\paragraph{Comparison of methodologies.}
We include the comparison to show parity with other training methods, some of which directly optimize for one or both scores, while \ours optimizes neither score.
Our post-training uses only the frozen teacher and training prompts, with no real image, reward model, or preference
model, so both predictors are held out for it.
RTDMD, in contrast, uses both scores as training rewards in its official SD3.5 Medium recipe, and its lead of 4.03
HPSv2 points is the expected result of that training.
DMD2, SiD-adv., and Flash Diffusion do not train on these predictors, but they do train on real images through an
adversarial loss.

\paragraph{Results.}
\ours reaches 29.33 HPSv2 and 22.76 PickScore.
Setting RTDMD (direct external reward model optimization) aside, the other eight students span 26.58 to 30.30 and 22.32 to 23.17, and \ours lies inside both
ranges.
It ranks third of the five teacher-only students, behind SwD and DMD, and it is ahead of DMD2 and Flash Diffusion
although both train on real images.
This method also scores above its own teacher.

Two observations help to weigh these numbers.
Six of the eight baselines score above the teacher on both predictors, yet all eight are worse than it in FID and in
diversity (\cref{tab:supp_heldout}). This indicates that predicted preference can rise while a student moves away from the distribution
of its teacher.
Both predictors also judge single images and cannot register a loss of diversity.
SwD has the highest scores among the students without reward training and the lowest LPIPS diversity in
\cref{tab:supp_heldout,tab:supp_div}.

\section{Diversity under Other Protocols}
\label{sec:supp_div}

\MainTab{} measures diversity on GenEval prompts with four seeds.
Since diversity metrics depend on the prompt set, sample quantity, and the feature space,
\cref{tab:supp_div} repeats the comparison under the protocols of two prior works and on four other prompt sets.

\paragraph{Protocol.}
Following DMD2, LPIPS represents the mean pairwise perceptual distance between the samples of a prompt.
Following DP-DMD, the DINOv3 and CLIP columns report one minus the mean pairwise cosine similarity of image features,
which respond mostly to semantic content.
The prompt sets are 200 PartiPrompts~\cite{yu2022parti} drawn at random with a fixed seed and stratified by category,
the 200 DrawBench prompts~\cite{saharia2022imagen}, 80 detailed prompts that we wrote, and 28 generic prompts, 24 of
them short descriptions such as ``a photo of a dog''.
Every model generates from the same noises, and no model, prompt, or noise is excluded.
We compare each teacher and baseline entry with \ours by a paired bootstrap over prompts.

\paragraph{Results.}
\ours is the most diverse student in all seven columns, and every baseline entry is significantly lower, except that
Flash Diffusion ties it in DINOv3 diversity on the detailed prompts.
In LPIPS it exceeds the best baseline of each column by 0.063 to 0.085.
The lead holds for perceptual and semantic features, for 4, 9, and 16 samples per prompt, and for short and long
prompts.
It also holds against DP-DMD, which is designed to preserve diversity, under DP-DMD's own protocol (0.178 against
0.132 and 0.426 against 0.363 in DINOv3).

\ours also exceeds its teacher at guidance 3.5 in the LPIPS and CLIP columns and ties it in the two DINOv3 columns.
This is consistent with its targets, which include the free configuration, and that configuration is more diverse
than the teacher at guidance 3.5 (\cref{fig:supp_targets}).
The prompt sets and feature extractors are chosen by us.

\paragraph{Precision and recall.}
Higher diversity is only advantageous if the additional variation is realistic, so \cref{tab:supp_pr} compares generated and real images.
On the first 10{,}000 captions of the COCO-2014 set of \MainTab{}, each model's images are compared with the
10{,}000 matching real images.
Precision is the share of generated images that lie on the manifold of the real ones, and recall is the share of real
images that lie on the manifold of the generated ones~\cite{kynkaanniemi2019precision}.
Both use five nearest neighbors in the Inception features of FID.
FD-DINOv2 is the Fr\'echet distance in DINOv2 ViT-L/14 features~\cite{stein2023exposing}.

\begin{table}[t]
\centering
\footnotesize
\setlength{\tabcolsep}{6pt}
\begin{tabular*}{0.9\columnwidth}{@{\extracolsep{\fill}}lccc@{}}
\toprule
Method & FD-DINOv2$\downarrow$ & Precision$\uparrow$ & Recall$\uparrow$ \\
\midrule
\textcolor{muted}{Teacher (CFG 3.5)} & \textcolor{muted}{226.0} & \textcolor{muted}{0.793} & \textcolor{muted}{0.568} \\
\midrule
\grouprow{4}{Teacher only}
DMD             & 293.4 & 0.823 & 0.431 \\
SwD             & 301.7 & \textbf{0.842} & 0.406 \\
DP-DMD          & 268.1 & 0.806 & 0.458 \\
$\pi$-Flow      & 233.2 & 0.823 & 0.520 \\
\midrule
\grouprow{4}{Real images or rewards}
DMD2            & 239.8 & 0.822 & 0.543 \\
RTDMD           & 414.7 & 0.767 & 0.285 \\
SiD-adv.        & 295.1 & 0.734 & 0.482 \\
Flash Diffusion & 274.8 & 0.790 & 0.454 \\
\midrule
\ours & \textbf{231.3} & 0.789 & \textbf{0.554} \\
\bottomrule
\end{tabular*}
\caption{\textbf{Precision and recall.} FD-DINOv2, precision, and recall on 10{,}000 COCO-2014 captions of
\MainTab{}, against the matching real images, with baselines grouped as in \MainTab{}. \ours is the mean of three
training runs. Student bests are \textbf{bold}.}
\label{tab:supp_pr}
\end{table}
\ours has the highest recall among the students (0.554, against 0.543 for DMD2 and 0.568 for the teacher) and the
lowest FD-DINOv2 (231.3, against 233.2 for $\pi$-Flow).
Its diversity therefore covers real images, and the three leading students are the same when Inception features are
replaced by DINOv2 features.
On precision, five baselines exceed the teacher's precision of 0.793, and all five have a lower recall than the teacher.
This is expected from a student that concentrates on the most typical outputs of its teacher.
\ours instead stays within 0.004 of the teacher in precision and within 0.014 in recall.
This behavior is intended since distillation should reproduce the distribution of the teacher and not a narrower
version.

\paragraph{Sampling at \mbox{$1024\times1024$} resolution.}
\ours is trained only at \mbox{$512\times512$}.
\cref{tab:supp_res} samples the same student at \mbox{$1024\times1024$} without retraining, with FID-30k as in \MainTab{}
and the other metrics as in \cref{tab:supp_pr}.

\begin{table}[t]
\centering
\footnotesize
\setlength{\tabcolsep}{3pt}
\begin{tabular*}{\columnwidth}{@{\extracolsep{\fill}}lcccc@{}}
\toprule
Resolution & FID-30k$\downarrow$ & FD-DINOv2$\downarrow$ & Precision$\uparrow$ & Recall$\uparrow$ \\
\midrule
\mbox{$512\times512$} (training) & 15.08 & 231.3 & 0.789 & 0.554 \\
\mbox{$1024\times1024$}          & 17.44 & 235.0 & 0.774 & 0.543 \\
\bottomrule
\end{tabular*}
\caption{\textbf{Sampling at \mbox{$1024\times1024$} without retraining.} Three training runs of \ours (averaged), trained at
\mbox{$512\times512$} and sampled at both resolutions. FID-30k as in \MainTab{}; the other metrics as in
\cref{tab:supp_pr}. The
\mbox{$1024\times1024$} samples are downsampled to \mbox{$512\times512$} before scoring.}
\label{tab:supp_res}
\end{table}
Sampling at the higher resolution causes only a modest drop in quality.
FID-30k rises from 15.08 to 17.44, and precision and recall fall by 0.015 and 0.011.
At \mbox{$1024\times1024$} its FID-30k is still on par with the two best baselines of \MainTab{} (17.36 and 17.59).
We do not present this resolution as a tuned operating point; rather, that the student does not break when the resolution changes.

\section{Post-Training Additional Students}
\label{sec:supp_plug}

\begin{table}[t]
\centering
\footnotesize
\setlength{\tabcolsep}{4.5pt}
\begin{tabular}{@{}lcccccc@{}}
\toprule
 & \multicolumn{2}{c}{FID-30k$\downarrow$} & \multicolumn{2}{c}{LPIPS$\uparrow$} & \multicolumn{2}{c}{GenEval$\uparrow$} \\
\cmidrule(lr){2-3}\cmidrule(lr){4-5}\cmidrule(l){6-7}
Starting student & Before & After & Before & After & Before & After \\
\midrule
DMD initialization & 23.04 & \textbf{15.08} & 0.614 & \textbf{0.711} & \textbf{0.708} & 0.685 \\
DMD2               & 17.69 & \textbf{15.71} & 0.671 & \textbf{0.681} & 0.689 & \textbf{0.691} \\
Flash Diffusion    & 20.21 & \textbf{16.82} & 0.597 & \textbf{0.692} & 0.590 & \textbf{0.646} \\
\bottomrule
\end{tabular}
\caption{\textbf{\ours applied to other students.} The values plotted in \MainFigPlug{}(a,\,b): three (DMD, DMD2, Flash) four-step
students before and after 500 updates of \ours. DMD2 is sampled with our schedule. LPIPS is the COCO diversity of
\MainTab{}. The best value of each before/after pair is \textbf{bold}.}
\label{tab:supp_plug}
\end{table}

\cref{tab:supp_plug} lists the values plotted in \MainFigPlug{}(a,\,b), where the same 500 updates are applied to
three four-step students of different origin.
Our DMD initialization is trained from the teacher alone, while DMD2 and Flash Diffusion are trained with real images
and an adversarial loss.
The post-training itself uses only the teacher and prompts in all three cases.

FID falls and LPIPS rises for every student, and the gain is largest where the student starts furthest from the
targets.
More important is where the students end: their FID values differ by up to 5.35 before post-training and by at most 1.74 afterwards, close to the 16.64 of the
routed targets in \MainTab{}.
The outcome is thus determined mainly by the targets and the matching loss, and much less by the initial student.

GenEval moves toward the routed targets (0.684) from both sides.
Flash Diffusion rises from 0.590 to 0.646, DMD2 stays near 0.69, and the DMD initialization, which starts above the
targets at 0.708, settles at 0.685.
This small decrease is the student moving to the composition level of its targets, as target inheritance predicts (\MainSecInherit).
The DMD2 row is sampled with our schedule before and after post-training, so starting values differ slightly from
\MainTab{}.

\section{Training Cost}
\label{sec:supp_cost}

\begin{table}[t]
\centering
\footnotesize
\setlength{\tabcolsep}{4pt}
\begin{tabular}{@{}llr@{}}
\toprule
Method & Schedule & H100-hours \\
\midrule
DP-DMD          & 6.25k iterations & 49.1 \\
$\pi$-Flow      & 9k iterations & 68.9 \\
DMD             & init.\ + 500 updates & 80.5 \\
Flash Diffusion & 20k iterations & 88.9 \\
\ours           & init.\ + 500 updates & 95.9 \\
\quad initialization & DMD, 500 updates & 39.8 \\
\quad post-training & 500 updates & 56.1 \\
DMD2            & 20k iterations & 149.0 \\
RTDMD           & 15k + 1k iterations & 248.2 \\
SwD             & 3k iterations + data & 334.4 \\
\bottomrule
\end{tabular}
\caption{\textbf{Training cost in steady-state H100 GPU-hours} (iteration time $\times$ iterations $\times$ GPUs).
All entries are full runs: iteration time for training process from the run evaluated in \MainTab{}. SiD-adv.\ is not listed: its authors estimate 568.5 H100-hours for its first, data-free stage and do not report the length of its adversarial stage~\cite{sidadv2025}.}
\label{tab:supp_cost}
\end{table}

\cref{tab:supp_cost} lists the per-method costs summarized in \MainSecCost{}.
All values are steady-state H100 GPU-hours and exclude start-up, checkpointing, and the image-data
preparation of DMD2 and Flash Diffusion.

\paragraph{Interpretation.}
We observe that \ours trains at a cost comparable to that of other few-step students.
Our 95.9 H100-hours lie in the middle of compared methods, with four methods below (49.1 to 88.9) and three above (149.0 to 334.4).
Each method follows its own schedule, so the table compares complete recipes and not equal budgets.
The total of \ours includes its DMD initialization, and the post-training itself accounts for 56.1 hours, which is all
that is needed when it is applied to an existing student (\cref{tab:supp_plug}).
Per update, \ours costs more than DMD (56.1 against 40.7 for 500 updates), since each update also renders teacher
targets.
Finally, \ours needs no image data, whose preparation is excluded for DMD2 and Flash Diffusion.
None of the four cheaper methods matches the FID or the diversity of \ours in \MainTab{} or \cref{tab:supp_heldout}.

\section{Additional Qualitative Results}
\label{sec:supp_qual}

\begin{figure*}[p]
\centering
\setlength{\tabcolsep}{0pt}\renewcommand{\arraystretch}{0}
\begin{tabular}{@{}r@{\hspace{5pt}}l@{}}
\multicolumn{2}{@{}l@{}}{\rule{0pt}{11pt}\small\textbf{``A photo of a dog''}}\\[5.5pt]
\footnotesize Teacher & \raisebox{-0.42\height}{\includegraphics[width=0.8\textwidth]{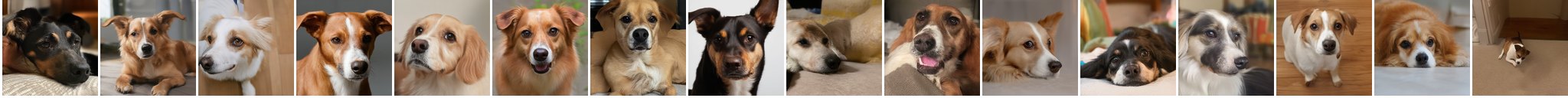}}\\[0.6pt]
\footnotesize \textbf{Ours} & \raisebox{-0.42\height}{\includegraphics[width=0.8\textwidth]{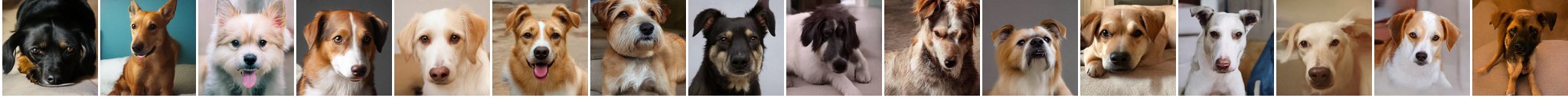}}\\[0.6pt]
\footnotesize DMD & \raisebox{-0.42\height}{\includegraphics[width=0.8\textwidth]{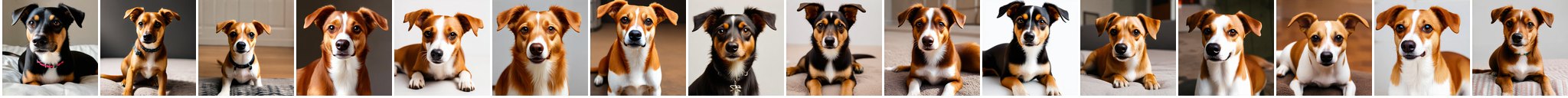}}\\[0.6pt]
\footnotesize DMD2 & \raisebox{-0.42\height}{\includegraphics[width=0.8\textwidth]{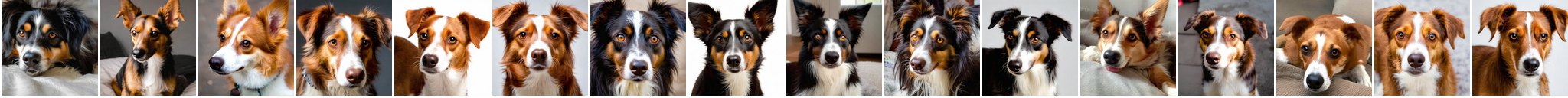}}\\[0.6pt]
\footnotesize $\pi$-Flow & \raisebox{-0.42\height}{\includegraphics[width=0.8\textwidth]{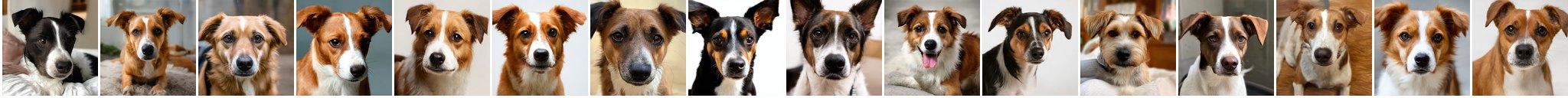}}\\[0.6pt]
\footnotesize DP-DMD & \raisebox{-0.42\height}{\includegraphics[width=0.8\textwidth]{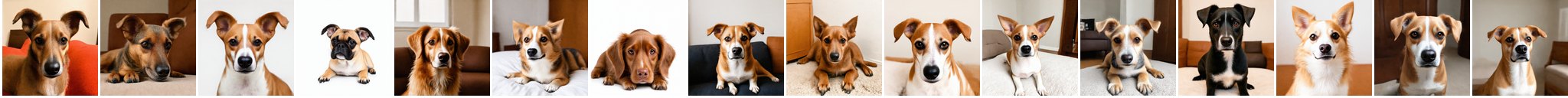}}\\[0.6pt]
\footnotesize Flash Diff. & \raisebox{-0.42\height}{\includegraphics[width=0.8\textwidth]{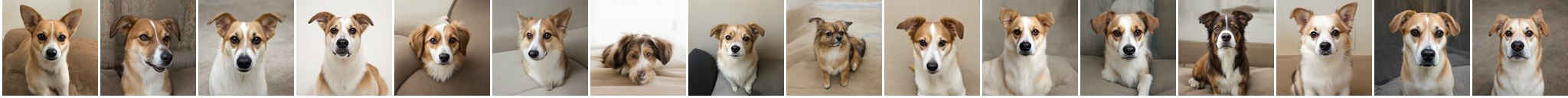}}\\[0.6pt]
\footnotesize SwD & \raisebox{-0.42\height}{\includegraphics[width=0.8\textwidth]{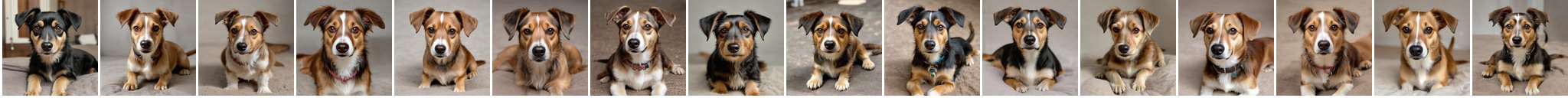}}\\[0.6pt]
\footnotesize RTDMD & \raisebox{-0.42\height}{\includegraphics[width=0.8\textwidth]{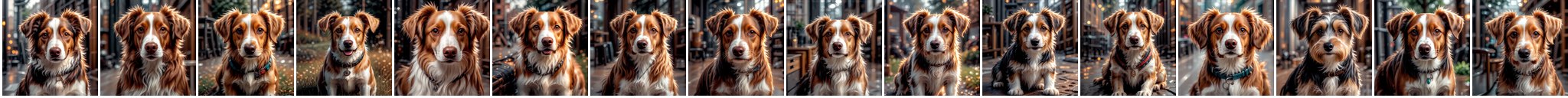}}\\[0.6pt]
\footnotesize SiD-adv. & \raisebox{-0.42\height}{\includegraphics[width=0.8\textwidth]{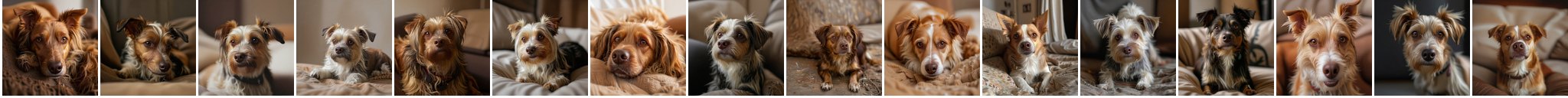}}\\[0.6pt]
\\[4pt]
\multicolumn{2}{@{}l@{}}{\rule{0pt}{11pt}\small\textbf{``A portrait of an old man''}}\\[5.5pt]
\footnotesize Teacher & \raisebox{-0.42\height}{\includegraphics[width=0.8\textwidth]{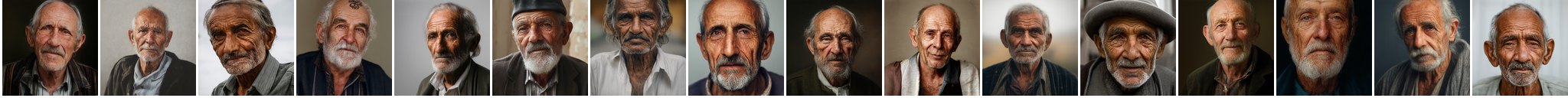}}\\[0.6pt]
\footnotesize \textbf{Ours} & \raisebox{-0.42\height}{\includegraphics[width=0.8\textwidth]{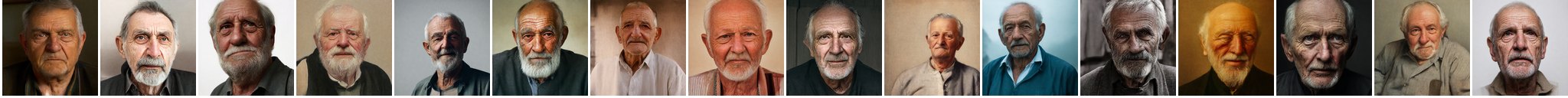}}\\[0.6pt]
\footnotesize DMD & \raisebox{-0.42\height}{\includegraphics[width=0.8\textwidth]{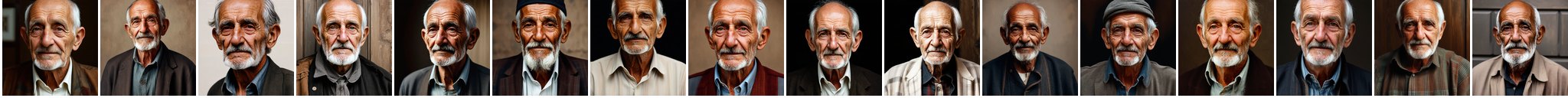}}\\[0.6pt]
\footnotesize DMD2 & \raisebox{-0.42\height}{\includegraphics[width=0.8\textwidth]{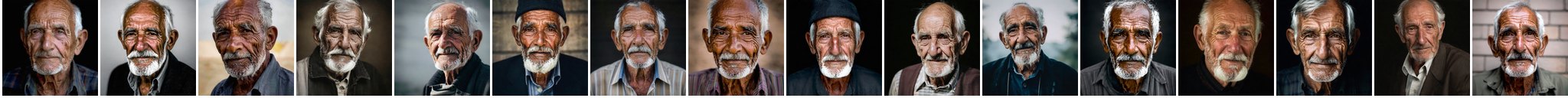}}\\[0.6pt]
\footnotesize $\pi$-Flow & \raisebox{-0.42\height}{\includegraphics[width=0.8\textwidth]{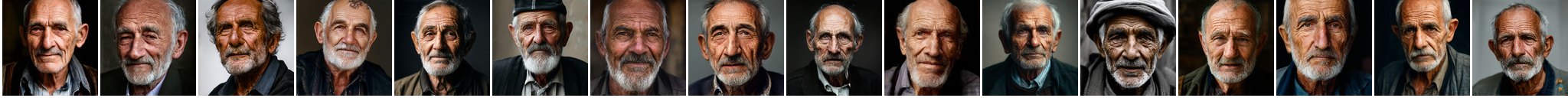}}\\[0.6pt]
\footnotesize DP-DMD & \raisebox{-0.42\height}{\includegraphics[width=0.8\textwidth]{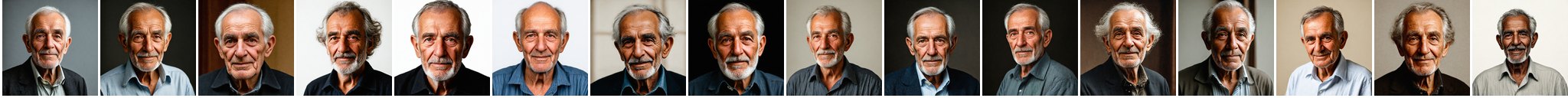}}\\[0.6pt]
\footnotesize Flash Diff. & \raisebox{-0.42\height}{\includegraphics[width=0.8\textwidth]{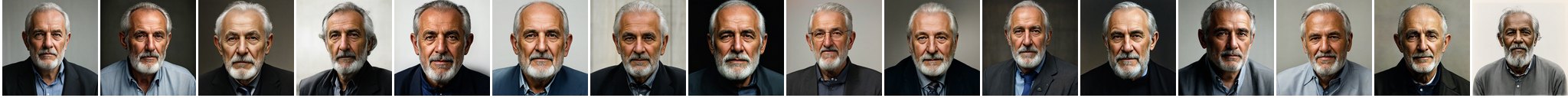}}\\[0.6pt]
\footnotesize SwD & \raisebox{-0.42\height}{\includegraphics[width=0.8\textwidth]{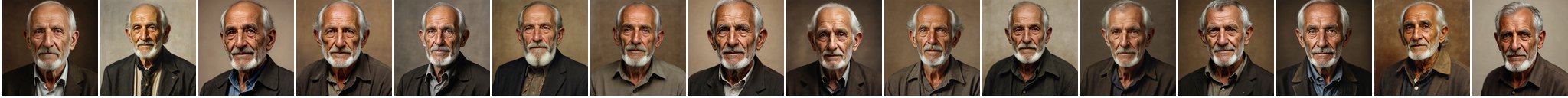}}\\[0.6pt]
\footnotesize RTDMD & \raisebox{-0.42\height}{\includegraphics[width=0.8\textwidth]{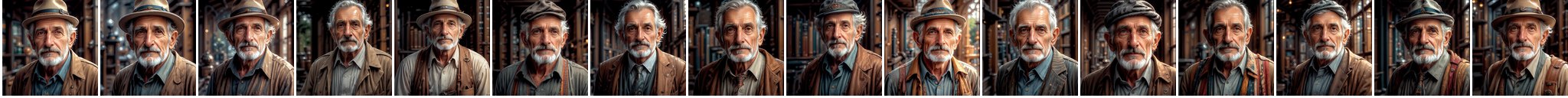}}\\[0.6pt]
\footnotesize SiD-adv. & \raisebox{-0.42\height}{\includegraphics[width=0.8\textwidth]{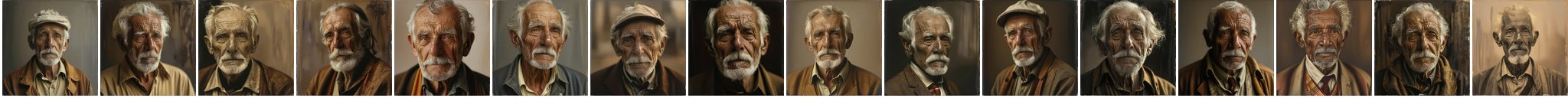}}\\[0.6pt]
\\[4pt]
\end{tabular}
\caption{\textbf{Sixteen consecutive noises per prompt (1/2).} Each column is one noise shared by all models. No noise is selected.}
\label{fig:supp_div_a}
\end{figure*}

\begin{figure*}[p]
\centering
\setlength{\tabcolsep}{0pt}\renewcommand{\arraystretch}{0}
\begin{tabular}{@{}r@{\hspace{5pt}}l@{}}
\multicolumn{2}{@{}l@{}}{\rule{0pt}{11pt}\small\textbf{``A photo of a cat''}}\\[5.5pt]
\footnotesize Teacher & \raisebox{-0.42\height}{\includegraphics[width=0.8\textwidth]{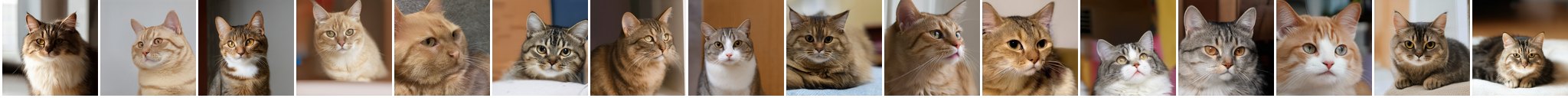}}\\[0.6pt]
\footnotesize \textbf{Ours} & \raisebox{-0.42\height}{\includegraphics[width=0.8\textwidth]{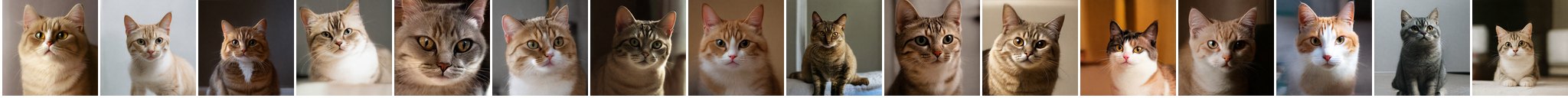}}\\[0.6pt]
\footnotesize DMD & \raisebox{-0.42\height}{\includegraphics[width=0.8\textwidth]{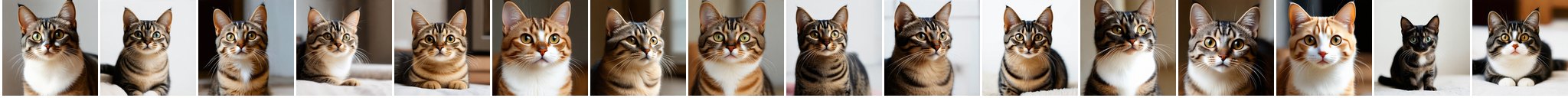}}\\[0.6pt]
\footnotesize DMD2 & \raisebox{-0.42\height}{\includegraphics[width=0.8\textwidth]{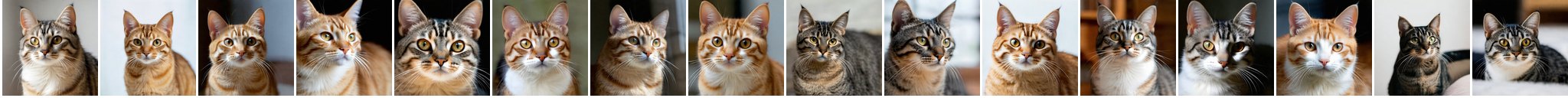}}\\[0.6pt]
\footnotesize $\pi$-Flow & \raisebox{-0.42\height}{\includegraphics[width=0.8\textwidth]{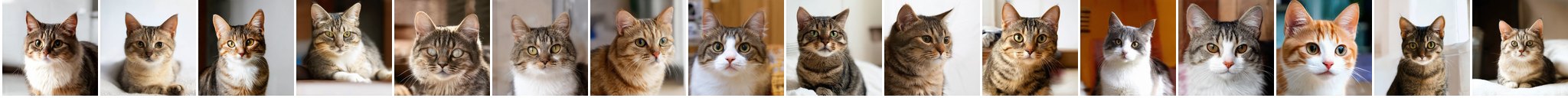}}\\[0.6pt]
\footnotesize DP-DMD & \raisebox{-0.42\height}{\includegraphics[width=0.8\textwidth]{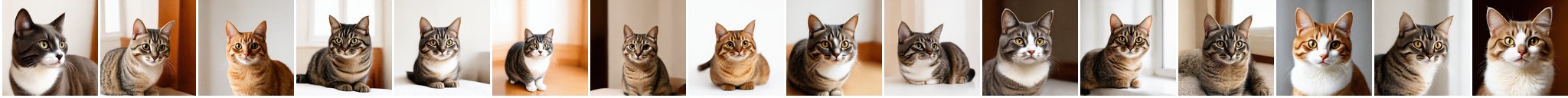}}\\[0.6pt]
\footnotesize Flash Diff. & \raisebox{-0.42\height}{\includegraphics[width=0.8\textwidth]{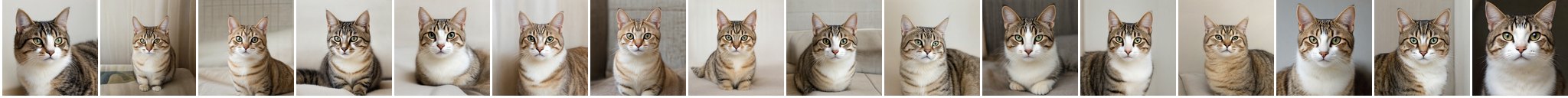}}\\[0.6pt]
\footnotesize SwD & \raisebox{-0.42\height}{\includegraphics[width=0.8\textwidth]{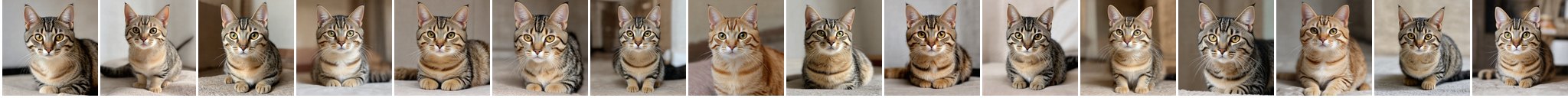}}\\[0.6pt]
\footnotesize RTDMD & \raisebox{-0.42\height}{\includegraphics[width=0.8\textwidth]{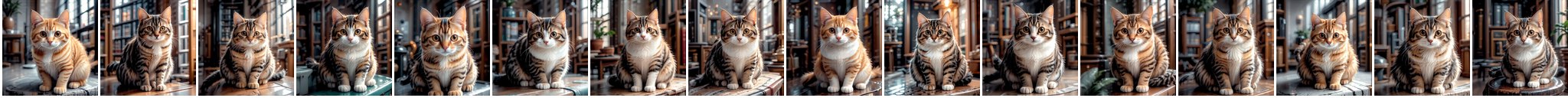}}\\[0.6pt]
\footnotesize SiD-adv. & \raisebox{-0.42\height}{\includegraphics[width=0.8\textwidth]{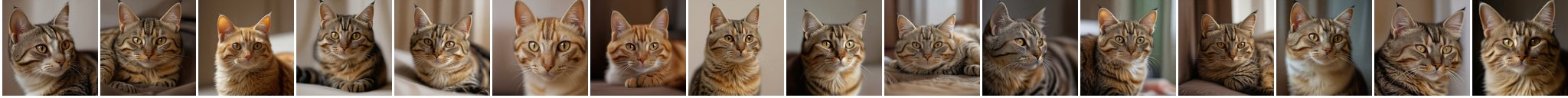}}\\[0.6pt]
\\[4pt]
\multicolumn{2}{@{}l@{}}{\rule{0pt}{11pt}\small\textbf{``A tree''}}\\[5.5pt]
\footnotesize Teacher & \raisebox{-0.42\height}{\includegraphics[width=0.8\textwidth]{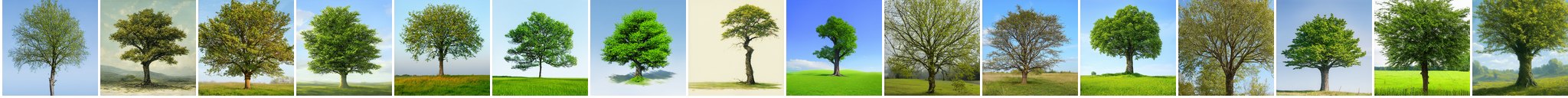}}\\[0.6pt]
\footnotesize \textbf{Ours} & \raisebox{-0.42\height}{\includegraphics[width=0.8\textwidth]{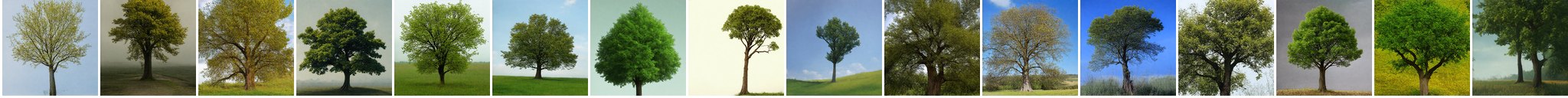}}\\[0.6pt]
\footnotesize DMD & \raisebox{-0.42\height}{\includegraphics[width=0.8\textwidth]{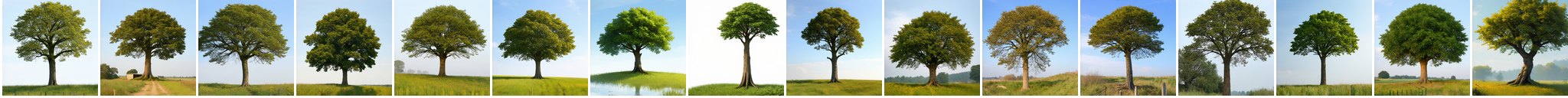}}\\[0.6pt]
\footnotesize DMD2 & \raisebox{-0.42\height}{\includegraphics[width=0.8\textwidth]{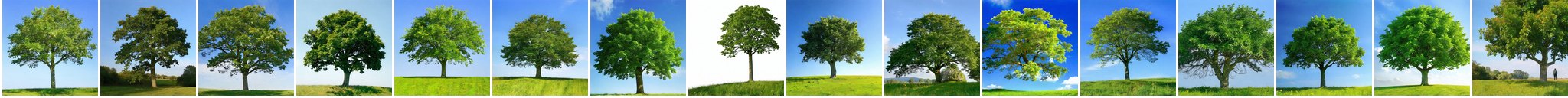}}\\[0.6pt]
\footnotesize $\pi$-Flow & \raisebox{-0.42\height}{\includegraphics[width=0.8\textwidth]{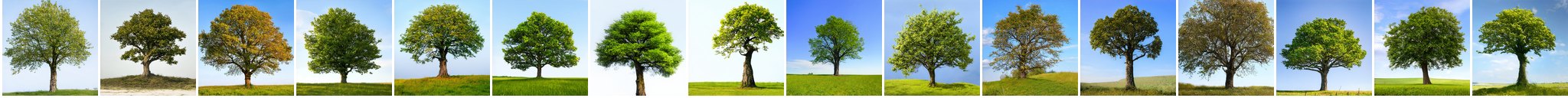}}\\[0.6pt]
\footnotesize DP-DMD & \raisebox{-0.42\height}{\includegraphics[width=0.8\textwidth]{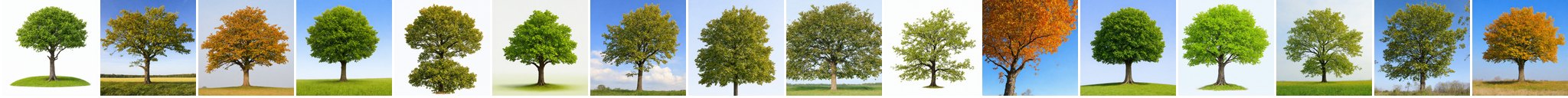}}\\[0.6pt]
\footnotesize Flash Diff. & \raisebox{-0.42\height}{\includegraphics[width=0.8\textwidth]{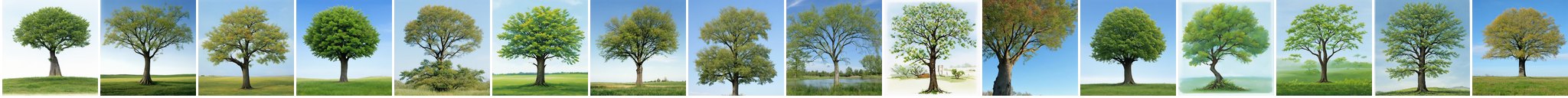}}\\[0.6pt]
\footnotesize SwD & \raisebox{-0.42\height}{\includegraphics[width=0.8\textwidth]{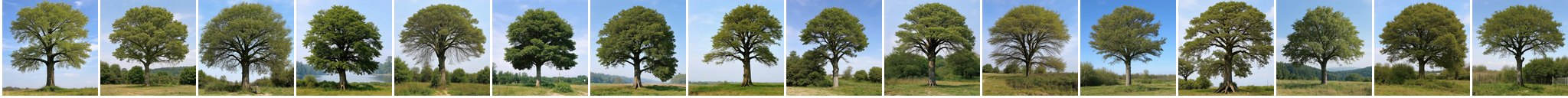}}\\[0.6pt]
\footnotesize RTDMD & \raisebox{-0.42\height}{\includegraphics[width=0.8\textwidth]{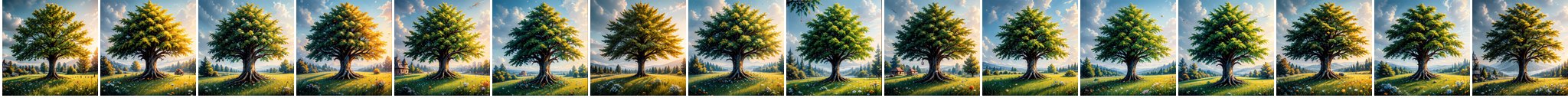}}\\[0.6pt]
\footnotesize SiD-adv. & \raisebox{-0.42\height}{\includegraphics[width=0.8\textwidth]{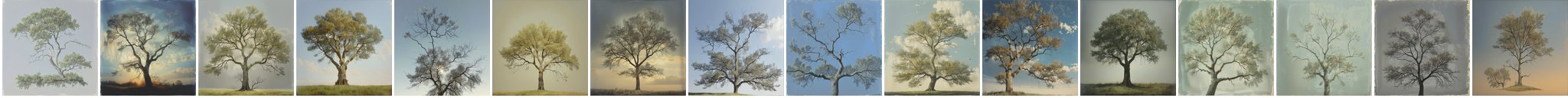}}\\[0.6pt]
\\[4pt]
\end{tabular}
\caption{\textbf{Sixteen consecutive noises per prompt (2/2).}}
\label{fig:supp_div_b}
\end{figure*}

\begin{figure*}[p]
\centering
\setlength{\tabcolsep}{0pt}\renewcommand{\arraystretch}{0}
\begin{tabular}{@{}l@{}}
\makebox[0.1000\textwidth]{\footnotesize Teacher}\makebox[0.1000\textwidth]{\footnotesize \textbf{Ours}}\makebox[0.1000\textwidth]{\footnotesize DMD}\makebox[0.1000\textwidth]{\footnotesize DMD2}\makebox[0.1000\textwidth]{\footnotesize $\pi$-Flow}\makebox[0.1000\textwidth]{\footnotesize DP-DMD}\makebox[0.1000\textwidth]{\footnotesize Flash Diff.}\makebox[0.1000\textwidth]{\footnotesize SwD}\makebox[0.1000\textwidth]{\footnotesize RTDMD}\makebox[0.1000\textwidth]{\footnotesize SiD-adv.}\\[3pt]
\parbox{\textwidth}{\rule{0pt}{8pt}\scriptsize ``A portrait of an elderly fisherman with a weathered face and a gray beard, wearing a yellow raincoat''}\\[2.8pt]
\includegraphics[width=\textwidth]{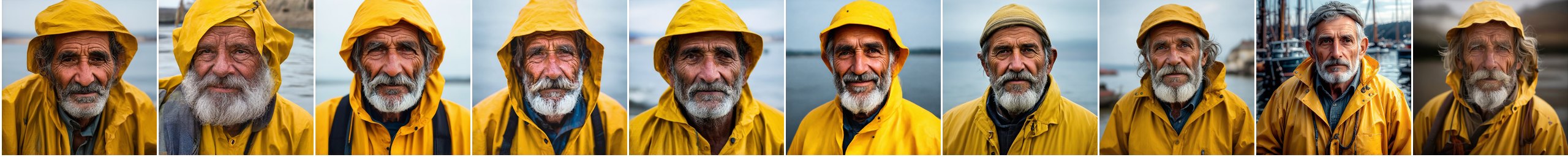}\\[1.5pt]
\parbox{\textwidth}{\rule{0pt}{8pt}\scriptsize ``A charcoal drawing of a lion's face''}\\[2.8pt]
\includegraphics[width=\textwidth]{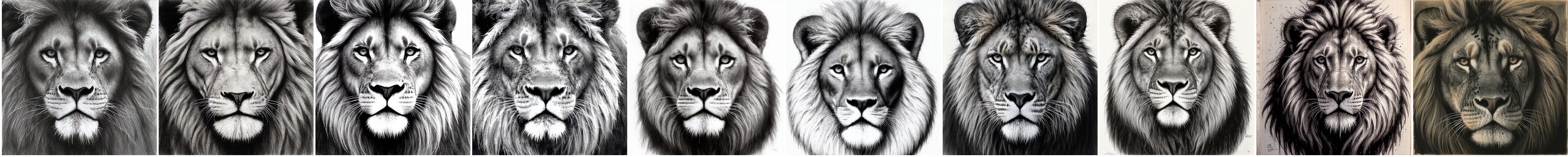}\\[1.5pt]
\parbox{\textwidth}{\rule{0pt}{8pt}\scriptsize ``An aerial view of a winding river through an autumn forest''}\\[2.8pt]
\includegraphics[width=\textwidth]{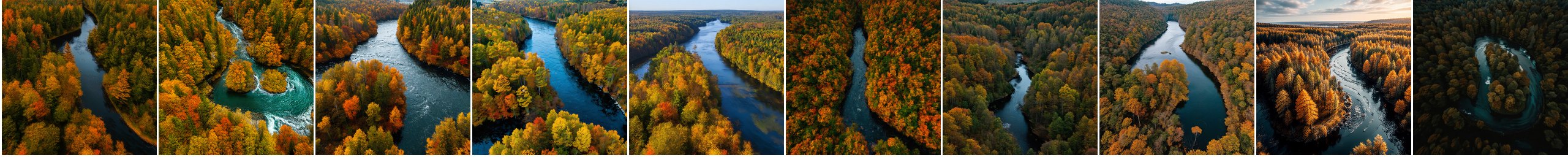}\\[1.5pt]
\parbox{\textwidth}{\rule{0pt}{8pt}\scriptsize ``A floating market with wooden boats full of fruit and flowers''}\\[2.8pt]
\includegraphics[width=\textwidth]{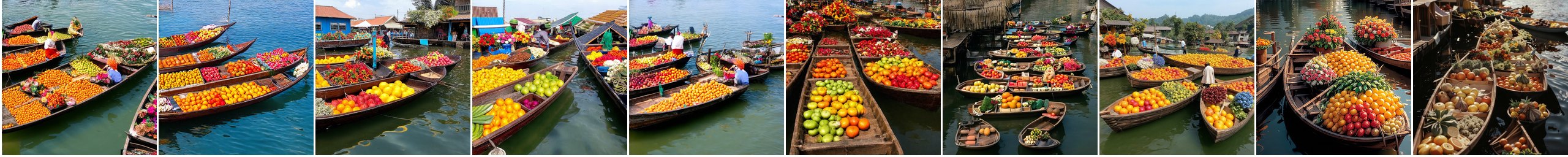}\\[1.5pt]
\parbox{\textwidth}{\rule{0pt}{8pt}\scriptsize ``A futuristic city skyline at night with neon lights reflected in wet streets''}\\[2.8pt]
\includegraphics[width=\textwidth]{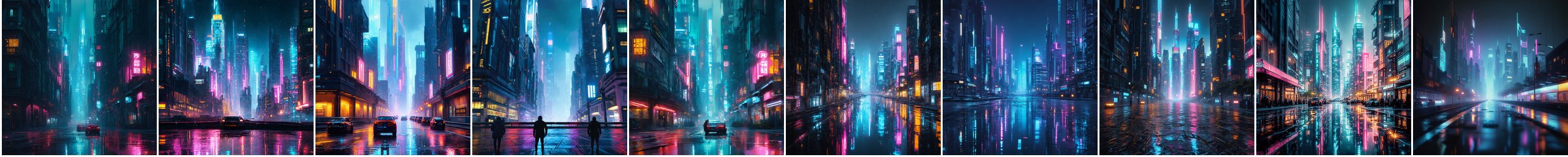}\\[1.5pt]
\parbox{\textwidth}{\rule{0pt}{8pt}\scriptsize ``A crystal cave with a glowing blue lake''}\\[2.8pt]
\includegraphics[width=\textwidth]{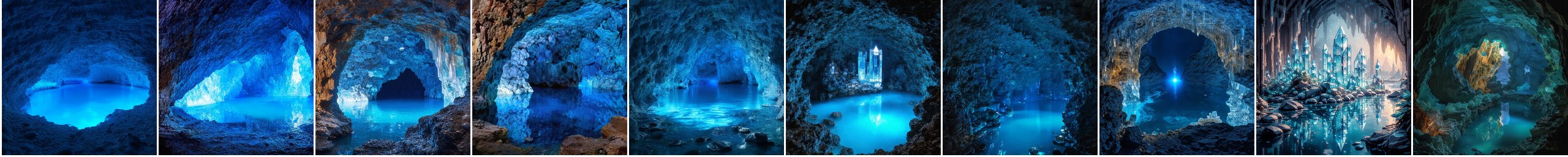}\\[1.5pt]
\parbox{\textwidth}{\rule{0pt}{8pt}\scriptsize ``A stained glass window depicting a peacock''}\\[2.8pt]
\includegraphics[width=\textwidth]{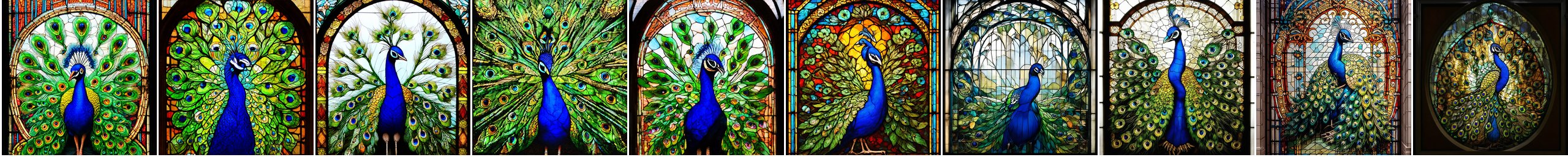}\\[1.5pt]
\parbox{\textwidth}{\rule{0pt}{8pt}\scriptsize ``A blue teapot next to three white cups on a red checkered tablecloth''}\\[2.8pt]
\includegraphics[width=\textwidth]{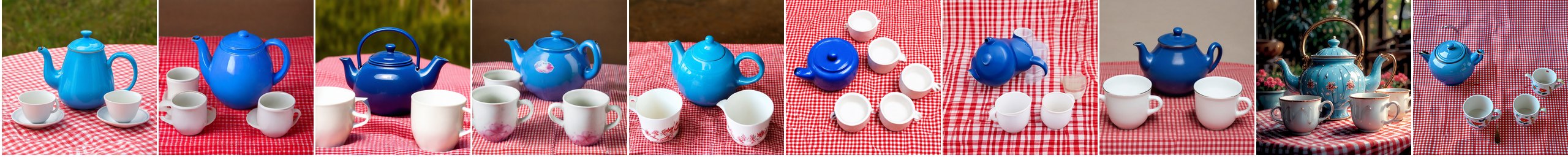}\\[1.5pt]
\end{tabular}
\caption{\textbf{All models from the same noise.} One row per prompt; all models in a row start from the same noise.}
\label{fig:supp_same}
\end{figure*}

\begin{figure*}[p]
\centering
\setlength{\tabcolsep}{0pt}\renewcommand{\arraystretch}{0}
\begin{tabular}{@{}r@{\hspace{5pt}}l@{}}
\multicolumn{2}{@{}l@{}}{\rule{0pt}{11pt}\small\textbf{``A paper-cut art landscape of layered mountains and a rising sun''}}\\[5.5pt]
\footnotesize Teacher & \raisebox{-0.42\height}{\includegraphics[width=0.72\textwidth]{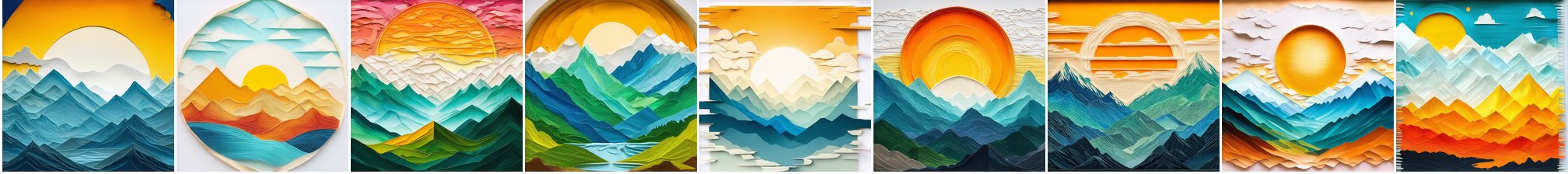}}\\[0.6pt]
\footnotesize Free targets & \raisebox{-0.42\height}{\includegraphics[width=0.72\textwidth]{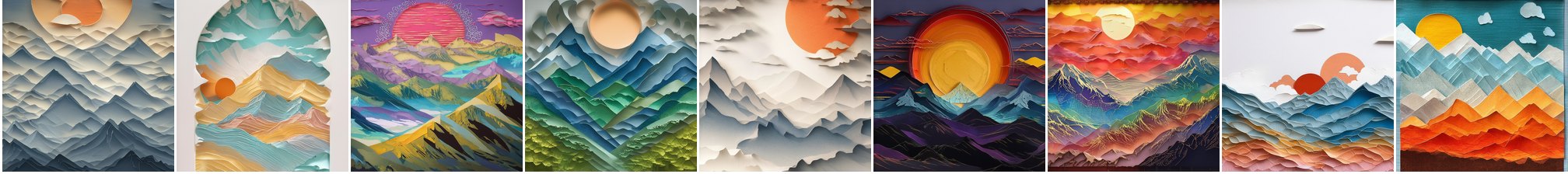}}\\[0.6pt]
\footnotesize Strict targets & \raisebox{-0.42\height}{\includegraphics[width=0.72\textwidth]{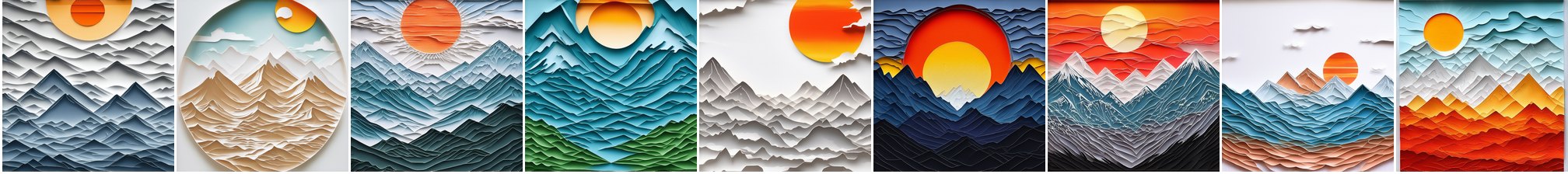}}\\[0.6pt]
\footnotesize \textbf{Ours} & \raisebox{-0.42\height}{\includegraphics[width=0.72\textwidth]{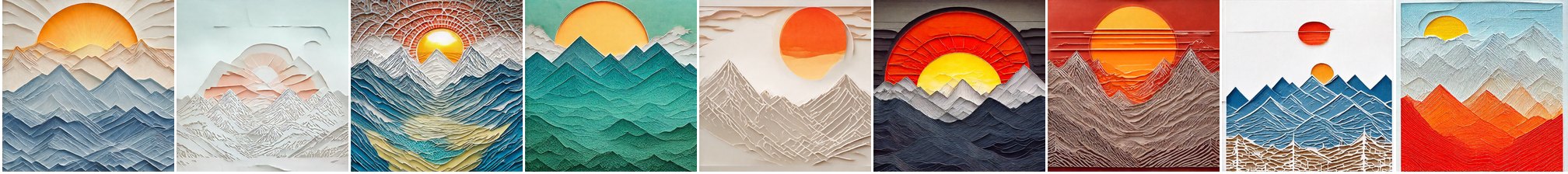}}\\[0.6pt]
\\[4pt]
\multicolumn{2}{@{}l@{}}{\rule{0pt}{11pt}\small\textbf{``A stag standing in a misty forest at dawn with sun rays through the trees''}}\\[5.5pt]
\footnotesize Teacher & \raisebox{-0.42\height}{\includegraphics[width=0.72\textwidth]{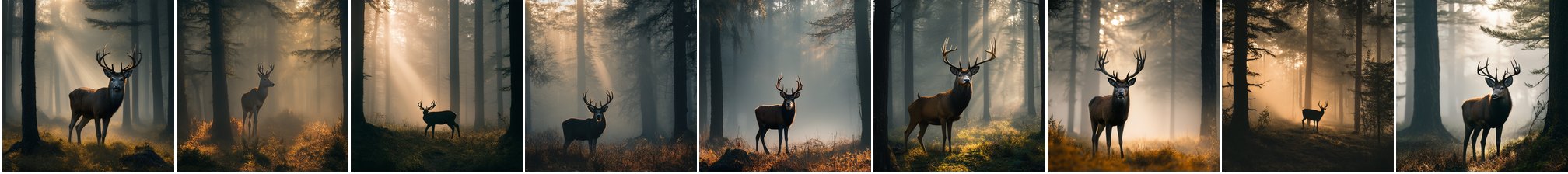}}\\[0.6pt]
\footnotesize Free targets & \raisebox{-0.42\height}{\includegraphics[width=0.72\textwidth]{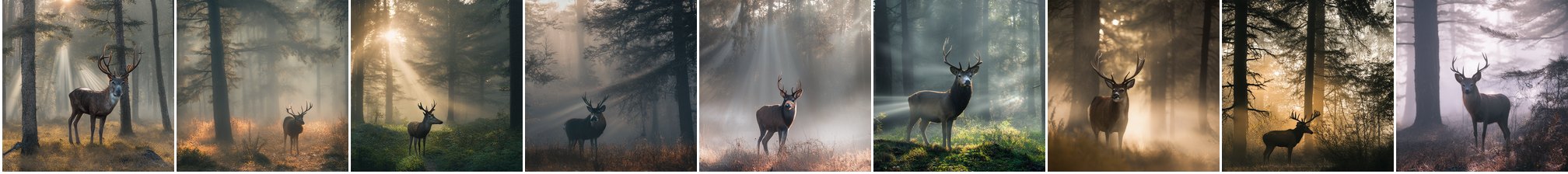}}\\[0.6pt]
\footnotesize Strict targets & \raisebox{-0.42\height}{\includegraphics[width=0.72\textwidth]{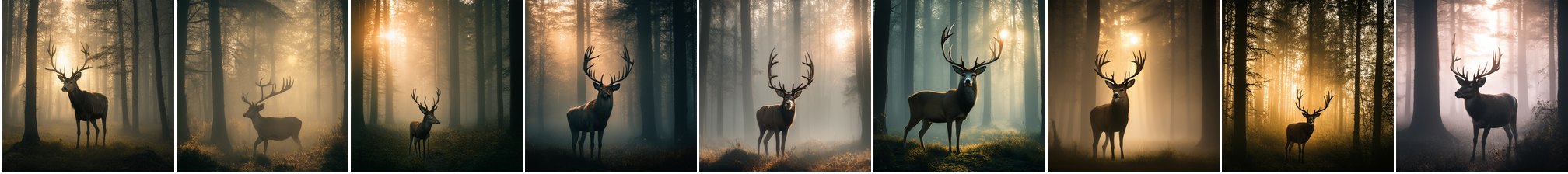}}\\[0.6pt]
\footnotesize \textbf{Ours} & \raisebox{-0.42\height}{\includegraphics[width=0.72\textwidth]{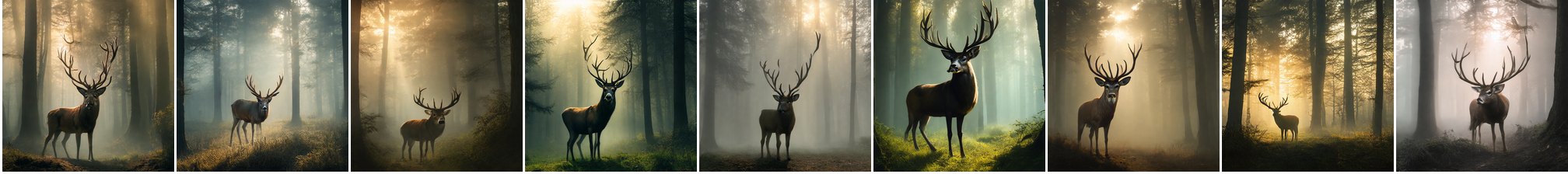}}\\[0.6pt]
\\[4pt]
\multicolumn{2}{@{}l@{}}{\rule{0pt}{11pt}\small\textbf{``A snowy mountain village at dusk with warm lights glowing in the windows''}}\\[5.5pt]
\footnotesize Teacher & \raisebox{-0.42\height}{\includegraphics[width=0.72\textwidth]{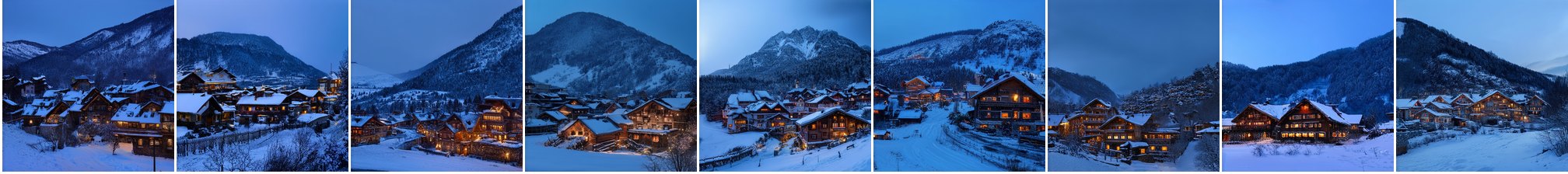}}\\[0.6pt]
\footnotesize Free targets & \raisebox{-0.42\height}{\includegraphics[width=0.72\textwidth]{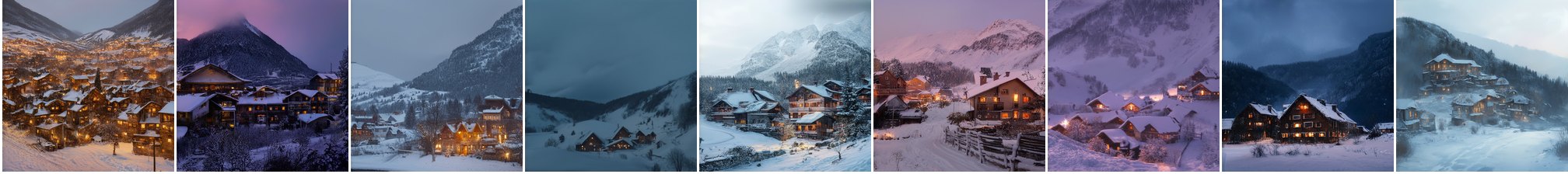}}\\[0.6pt]
\footnotesize Strict targets & \raisebox{-0.42\height}{\includegraphics[width=0.72\textwidth]{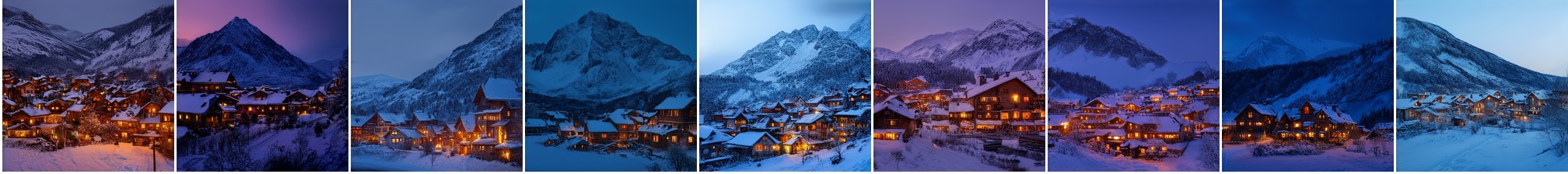}}\\[0.6pt]
\footnotesize \textbf{Ours} & \raisebox{-0.42\height}{\includegraphics[width=0.72\textwidth]{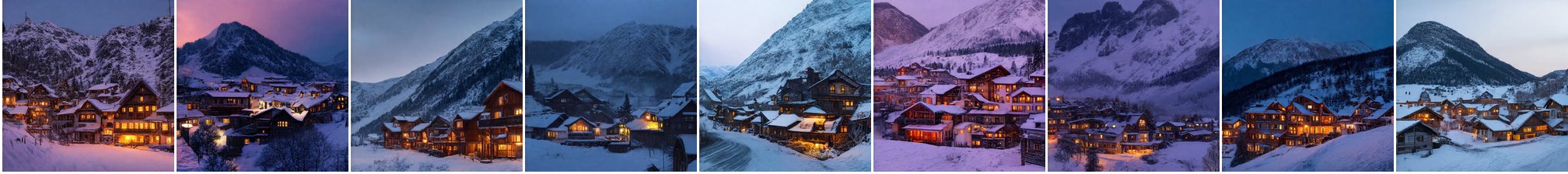}}\\[0.6pt]
\\[4pt]
\end{tabular}
\caption{\textbf{Teacher targets beside the student.} For three prompts and nine consecutive noises: the teacher at guidance 3.5, the teacher under the free and strict target configurations, and \ours from the same noise.}
\label{fig:supp_targets}
\end{figure*}

\begin{figure*}[p]
\centering
\setlength{\tabcolsep}{0pt}\renewcommand{\arraystretch}{0}
\begin{tabular}{@{}l@{}}
{\rule{0pt}{11pt}\small\textbf{(a) ImageNet \mbox{$256\times256$}, one step}}\\[6pt]
\makebox[0.2500\textwidth]{\footnotesize Teacher}\makebox[0.2500\textwidth]{\footnotesize \textbf{\ours}}\makebox[0.2500\textwidth]{\footnotesize Teacher}\makebox[0.2500\textwidth]{\footnotesize \textbf{\ours}}\\[3pt]
\makebox[0.5\textwidth][l]{\rule{0pt}{8pt}\scriptsize ``volcano''}\makebox[0.5\textwidth][l]{\rule{0pt}{8pt}\scriptsize ``alp''}\\[2.8pt]
\includegraphics[width=\textwidth]{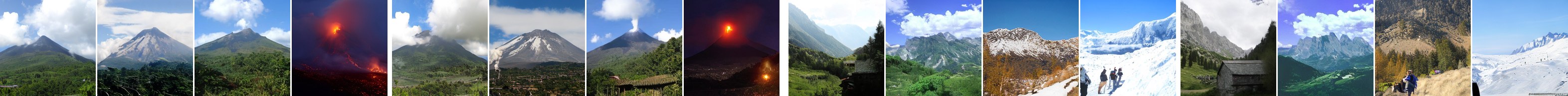}\\[1.5pt]
\makebox[0.5\textwidth][l]{\rule{0pt}{8pt}\scriptsize ``lighthouse''}\makebox[0.5\textwidth][l]{\rule{0pt}{8pt}\scriptsize ``castle''}\\[2.8pt]
\includegraphics[width=\textwidth]{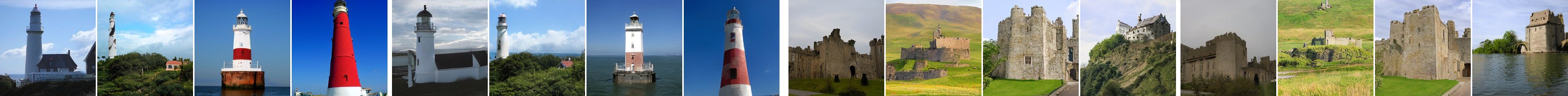}\\[1.5pt]
\makebox[0.5\textwidth][l]{\rule{0pt}{8pt}\scriptsize ``lion''}\makebox[0.5\textwidth][l]{\rule{0pt}{8pt}\scriptsize ``pizza''}\\[2.8pt]
\includegraphics[width=\textwidth]{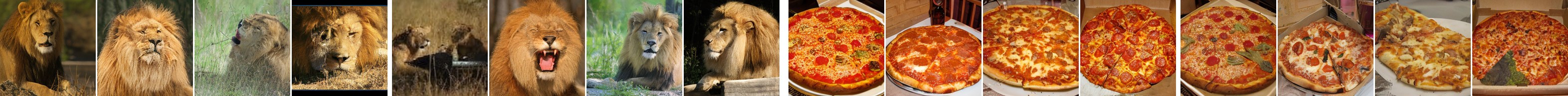}\\[1.5pt]
\end{tabular}\\[10pt]
\begin{tabular}{@{}l@{}}
{\rule{0pt}{11pt}\small\textbf{(b) Qwen-Image \mbox{$1024\times1024$}, four steps}}\\[6pt]
\makebox[0.5000\textwidth]{\footnotesize Teacher}\makebox[0.5000\textwidth]{\footnotesize \textbf{\ours}}\\[3pt]
\parbox{\textwidth}{\rule{0pt}{8pt}\scriptsize ``A field of sunflowers under a dramatic sunset sky''}\\[2.8pt]
\includegraphics[width=\textwidth]{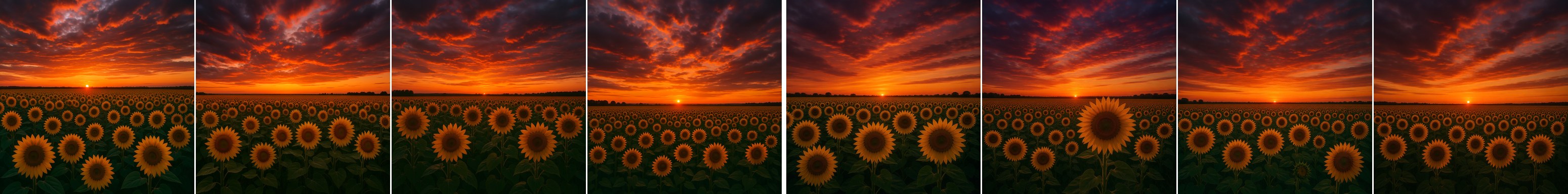}\\[1.5pt]
\parbox{\textwidth}{\rule{0pt}{8pt}\scriptsize ``A hot air balloon floating over green rolling hills at sunrise''}\\[2.8pt]
\includegraphics[width=\textwidth]{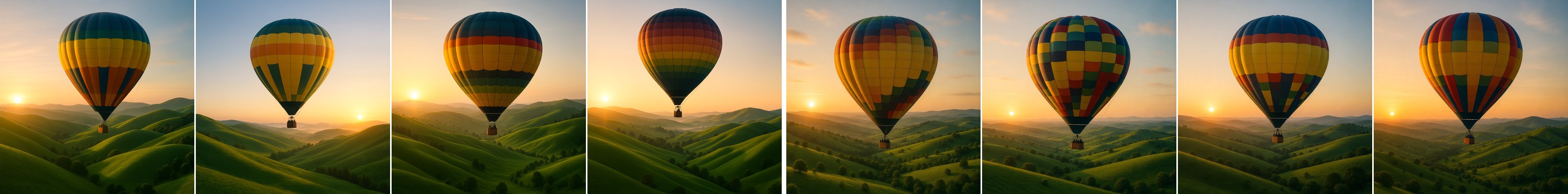}\\[1.5pt]
\parbox{\textwidth}{\rule{0pt}{8pt}\scriptsize ``A snowy mountain village at dusk with warm lights glowing in the windows''}\\[2.8pt]
\includegraphics[width=\textwidth]{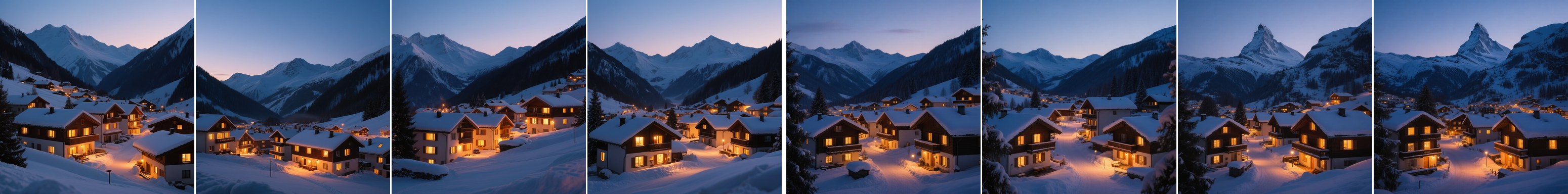}\\[1.5pt]
\parbox{\textwidth}{\rule{0pt}{8pt}\scriptsize ``A small wooden cabin in an autumn forest with orange leaves''}\\[2.8pt]
\includegraphics[width=\textwidth]{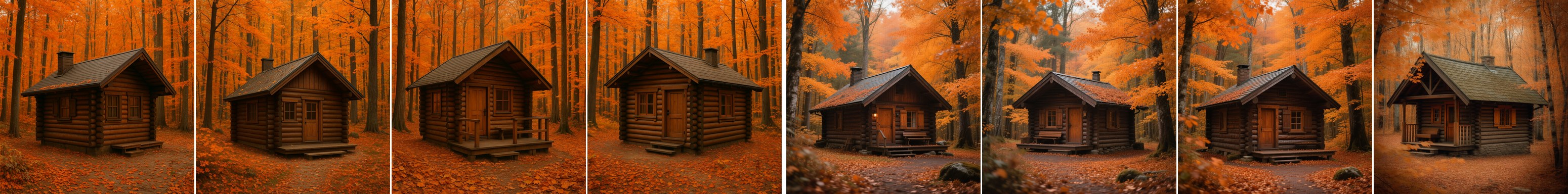}\\[1.5pt]
\parbox{\textwidth}{\rule{0pt}{8pt}\scriptsize ``A cat astronaut floating in a space station with Earth visible through the window''}\\[2.8pt]
\includegraphics[width=\textwidth]{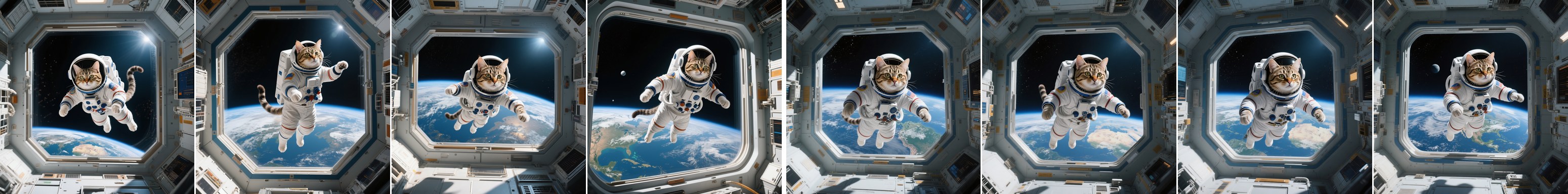}\\[1.5pt]
\end{tabular}
\caption{\textbf{Samples of ImageNet class-conditional (a) and Qwen-Image students (b).} For each class or prompt, the teacher and the student after \ours post-training, on the first four noises. Within a class or prompt, the teacher and student share the noise at each respective position.}
\label{fig:supp_general}
\end{figure*}

Except in \cref{fig:supp_general}, all images are \mbox{$512\times512$} samples from SD3.5 Medium models, with four steps for
every student.
Models that are compared share the initial noise, by column in \cref{fig:supp_div_a,fig:supp_div_b,fig:supp_targets}
and by row in \cref{fig:supp_same}.
Noises are not selected and samples are uncurated, with random selection.

\paragraph{Diversity.}
\cref{fig:supp_div_a,fig:supp_div_b} show sixteen consecutive noises for four of the 28 generic prompts of
\cref{tab:supp_div}.
Such short prompts leave the subject, pose, framing, and background open, and the teacher uses this freedom.
Most baselines do not.
RTDMD returns almost the same image for every noise, and SwD, DMD, and SiD-adv.\ keep one type of subject and one
composition.
DP-DMD, Flash Diffusion, DMD2, and $\pi$-Flow vary more but remain narrower than the teacher.
\ours varies subject, pose, and background from noise to noise, and its rows are the closest to those of the teacher.

\paragraph{Same-noise comparison.}
\cref{fig:supp_same} compares all ten models on eight of the 80 detailed prompts of \cref{tab:supp_div}, with one
sample per prompt.
A single sample cannot show diversity, so this figure checks per-image quality instead.
The samples of \ours are detailed and coherent and comparable in quality to those of the baselines, and the
differences between models are mostly differences in rendering style.
In the last row, the sample of \ours contains the three cups that the prompt asks for.

\paragraph{Targets and student.}
\cref{fig:supp_targets} demonstrates target inheritance patterns (\MainSecInherit).
Below the teacher at guidance 3.5, it shows the teacher under the free and strict target configurations of
\MainSecPick{}, which produce the training targets, and then the student, all from the same noise in each column.
The student largely follows the strict target in palette, layout, and framing.
In the paper-cut prompt, for example, the navy scene with a red sun, the teal mountains, and the red sky reappear in
the student at the positions of the corresponding targets.
This correspondence follows from seed coupling, which pulls each student sample toward the target of its own noise
(\MainSecMatch).
The nine student samples of a prompt still differ clearly from one another, so following the targets and keeping
diversity are compatible.

\paragraph{Additional image generators.}
\cref{fig:supp_general} displays the two other settings of \MainTabGeneral{}, a one-step class-conditional ImageNet
student at \mbox{$256\times256$} and a four-step Qwen-Image student at \mbox{$1024\times1024$}, next to their multi-step teachers
and from the same noises.
On ImageNet, the one-step student reproduces the subject, viewpoint, and lighting of the teacher's sample at most
positions.
On Qwen-Image, it keeps the scene, style, and level of detail of the teacher, while individual layouts differ more.

\clearpage%

\end{document}